%% file: main.tex
\documentclass[10pt,twocolumn,letterpaper]{article}

\usepackage[pagenumbers]{cvpr} 

\input{preamble}

\definecolor{cvprblue}{rgb}{0.21,0.49,0.74}
\usepackage[pagebackref,breaklinks,colorlinks,allcolors=cvprblue]{hyperref}

\def\confName{CVPR}
\def\confYear{2027}

\title{Not Just Fighting Back, But Aiming Right: Direction-Aware Test-Time Counterattacks for Robust Vision-Language Models}

\author{%
Chunchun Chen\textsuperscript{1}\quad
Li Gu\textsuperscript{1}\quad
Weidong Zhang\textsuperscript{1}\quad
Zhaokai Sun\textsuperscript{1}\quad
Yuxing Zhang\textsuperscript{2}\quad
Xiaofeng Cao\textsuperscript{1}\\
Yuanqiang Zhou\textsuperscript{1}\quad
Rui Fan\textsuperscript{1}\quad
Xin Sun\textsuperscript{3}\quad
Tiantian He\textsuperscript{4}\quad
Wei Ye\textsuperscript{1}\\
{\normalsize \textsuperscript{1}Tongji University}\quad
{\normalsize \textsuperscript{2}Shanghai Jiao Tong University}\quad
{\normalsize \textsuperscript{3}City University of Macau}\quad
{\normalsize \textsuperscript{4}A*STAR}\\
{\small\ttfamily \{c2chen, yew\}@tongji.edu.cn}
}
\begin{document}
\maketitle
\input{sec/0_abstract}    
\input{sec/1_intro}
\input{sec/2_related}
\input{sec/3_method}
\input{sec/4-exper}

\input{sec/5-conclu}
\section*{LLM Usage Statement}
We used AI tools solely to polish the language and improve the readability of the manuscript. All research ideas, methods, experiments, and analyses were developed by the authors. The authors reviewed and verified all AI-assisted revisions and take full responsibility for the final manuscript.
{
\small
\bibliographystyle{ieeenat_fullname}
\bibliography{main}
}

\input{sec/X_suppl}

\end{document}

%% file: preamble.tex
\usepackage{makecell}
\usepackage{cuted}
\usepackage{xcolor}
\usepackage{booktabs}
\usepackage{multirow}
\usepackage{colortbl,xcolor}
\usepackage{pifont}
\usepackage{arydshln}
\usepackage{booktabs}
\usepackage{tabularx}
\usepackage{xspace}
\usepackage{microtype}
\newcommand{\ourmethod}{{\fontfamily{lmtt}\selectfont \textbf{DART}}\xspace}
\newcommand{\llmname}[1]{{\fontfamily{cmtt}\selectfont {#1}}\xspace}

\definecolor{robgreen}{RGB}{205,240,210}
\definecolor{brickred}{RGB}{178,34,34}
\definecolor{lightblue}{RGB}{220,235,250}
\definecolor{deepblue}{RGB}{40,85,140}
\definecolor{mygreen}{RGB}{210,240,220}
\colorlet{lightyellow}{yellow!10}
\colorlet{deepblue}{blue!11}
\colorlet{impgreen}{mygreen!40}

%% file: sec/0_abstract.tex
\begin{strip}
    \vspace*{-55pt}
    \captionsetup{type=figure}
    \centering
    \includegraphics[width=\linewidth]{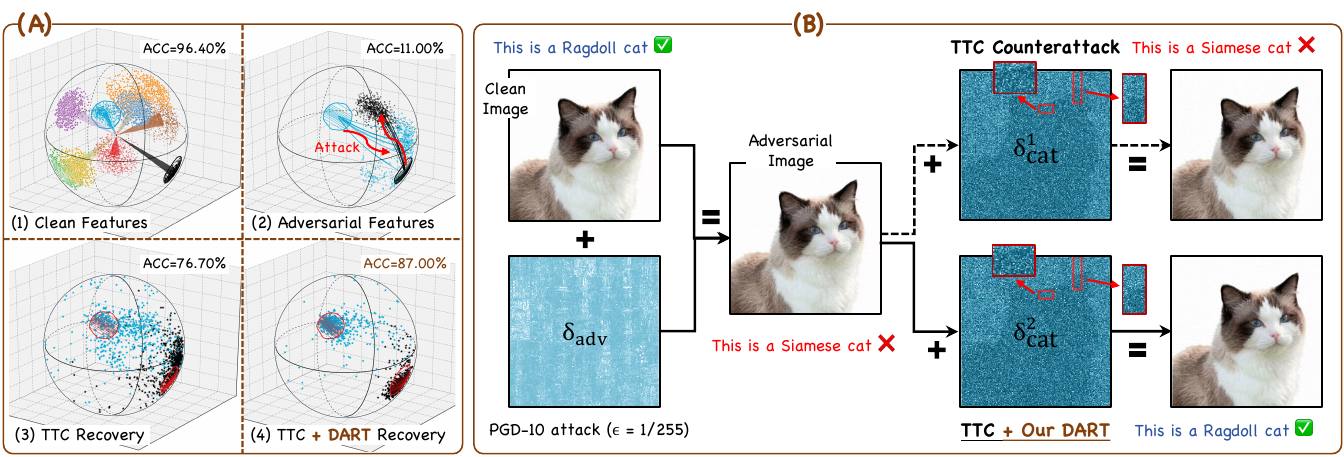}
    \vspace{-2.0em}
    \caption{Motivation of the proposed \ourmethod. \textbf{\textcolor{brown}{(A)}} CLIP image features on the STL10 hypersphere. \textbf{(1)} Clean images form well-separated class clusters, yielding 96.40\% accuracy, whereas \textbf{(2)} PGD perturbations disrupt the feature distribution and reduce accuracy to 11.00\%. \textbf{(3)} Test-Time Counterattack (TTC)~\cite{xing2025clip} achieves 76.70\% through direction-agnostic recovery, while \textbf{(4)} direction-aware TTC + \ourmethod raises it to 87.00\%. \textbf{\textcolor{brown}{(B)}} Counterattack example using a real-world photograph of a cat owned by one of the authors. A PGD-10 perturbation, $\boldsymbol{\delta}_{\mathrm{adv}}$, with budget $\epsilon=1/255$ changes the prediction from Ragdoll to Siamese. Direction-agnostic TTC fails to correct the prediction, whereas direction-aware TTC + \ourmethod restores the correct Ragdoll prediction using only visually imperceptible corrections, $\boldsymbol{\delta}^{1}_{\mathrm{cat}}$ and $\boldsymbol{\delta}^{2}_{\mathrm{cat}}$.}
    \label{fig:Motivation}
\end{strip}

\begin{abstract}
This paper investigates zero-shot robustness in vision-language models. Although models such as CLIP exhibit strong zero-shot capabilities, they remain vulnerable to perturbations. Recent test-time counterattack (TTC) methods improve robustness by moving representations away from adversarial regions. Without a specified target direction, however, this movement may lead representations into incorrect class regions. We address this limitation with a direction-aware objective comprising complementary attraction and repulsion. The attraction term uses a stable semantic anchor, constructed from transformation-consistent visual and fine-grained textual features, to guide representations toward the target class. The repulsion term uses weighted class textual prototype features to push representations away from untargeted classes, assigning the greatest weight to the least similar class. Together, these components transform test-time counterattacking from undirected escape into semantically guided recovery. Extensive experiments across diverse datasets and different attack settings show that the proposed plug-and-play module consistently improves the adversarial robustness of existing TTC-based methods.
\end{abstract}

%% file: sec/1_intro.tex
\vspace{-0.4em}
\section{Introduction}
\label{sec:intro}
\vspace{-0.4em}
\textit{``Escape alone is not recovery; direction matters. Effective recovery moves representations toward the correct semantic region while steering them away from misleading ones.''}

Vision-language models (VLMs)~\cite{qi2025vision,dong2026adapting} are widely used for zero-shot recognition. Among them, CLIP~\cite{radford2021learning} learns a shared image-text representation that transfers across recognition tasks without task-specific training, yet remains vulnerable to adversarial perturbations~\cite{zhao2023evaluating,fang2025one}. Improving its adversarial robustness while preserving its pretrained representations and zero-shot capabilities remains a key challenge.
Early approaches improve robustness through adversarial fine-tuning~\cite{mao2023understanding,wang2024pmg,schlarmann2024robustclip}. However, they incur substantial training costs and can impair the generalization of pretrained models. In this work, we investigate a low-cost approach to improving CLIP's adversarial robustness without retraining the large-scale foundation model for practical deployment.

An alternative pathway to retraining is test-time adaptation with frozen model parameters. Existing methods mainly follow three paradigms. 
\ding{182} \textit{Prompt Tuning} methods~\cite{li2024apt,sheng2025r,wang2025tapt,fu2026star} optimize prompts but do not directly recover perturbed visual features; e.g., R-TPT~\cite{sheng2025r} tunes textual prompts by minimizing pointwise entropy over selected low-entropy views and aggregates view predictions through reliability-weighted ensembling.
\ding{183} \textit{Feature-Space Correction} methods~\cite{tong2025zero,jang2026tvss,su2026atac,liu2026dbd} directly refine perturbed visual representations; e.g., AOM~\cite{tong2025zero} averages features of Gaussian-noised inputs to construct an anchor and corrects the original feature through a one-step linear movement along the anchor direction.
\ding{184} \textit{Input-Space Counterattacks}~\cite{xing2025clip,liu2025self,jiang2026doc,kim2026when} optimize additional input perturbations to mitigate adversarial corruption; e.g., TTC~\cite{xing2025clip} optimizes a bounded pixel-space perturbation to maximize the distance between the counterattacked and original input embeddings, helping representations escape falsely stable states.

Despite substantial progress in test-time adaptation methods, reliably guiding recovery toward the correct semantic region remains challenging. Most existing methods do not jointly determine which class should attract representations and which classes should repel them. AOM~\cite{tong2025zero} and DBD~\cite{liu2026dbd} derive anchors or recovery directions from augmented views but apply linear feature corrections without explicit class-wise repulsion. SCC~\cite{liu2025self} incorporates both attraction and repulsion, yet its hardest-negative selection excludes only the estimated pseudo-label. If this pseudo-label is incorrect, the true class may be repelled, potentially reinforcing semantic errors rather than correcting them.

These limitations motivate combining explicit semantic guidance with flexible optimization. Input-space counterattacks provide a suitable foundation: unlike prompt tuning, they directly modify corrupted visual inputs; unlike the one-step feature corrections in AOM~\cite{tong2025zero} and DBD~\cite{liu2026dbd}, they iteratively optimize corrective perturbations through the frozen visual encoder. This allows semantic attraction and repulsion to guide successive updates without modifying pretrained parameters. The key is to design a reliable directional objective for this optimization.

To address this challenge, we propose \textbf{D}irection-\textbf{A}wa\textbf{R}e \textbf{T}est-time counterattack (\ourmethod), which guides counterattacked representations toward the desired semantic region through complementary attraction and repulsion. We combine transformation-consistent visual and fine-grained textual class features into a stable semantic anchor for attraction. Class-conditioned textual repulsion assigns greater weights to less similar classes. Together, these components define a direction-aware objective for optimizing corrective input perturbations.
 Main contributions of this paper are:
\begin{itemize}
    \item[\ding{182}] \textit{Motivation Building.} We highlight the need for joint attraction and repulsion terms to navigate test-time counterattacks toward reliable, class-aware semantic recovery rather than simply escaping adversarial regions.
    
    \item[\ding{183}] \textit{Effective Solution.} We propose \ourmethod, which combines attraction toward a stable semantic anchor with class-conditioned repulsion from less similar classes, weighted according to their aggregated augmented view confidence.
    
    \item[\ding{184}] \textit{Empirical Validation.} Extensive experiments and ablation studies on diverse benchmarks demonstrate consistent robustness gains across multiple counterattack-based methods while maintaining competitive clean accuracy.
\end{itemize}

%% file: sec/2_related.tex
\vspace{-0.4em}
\section{Related Work}
\label{sec:related-work}
\vspace{-0.4em}

\noindent\textbf{Train-Time Robustness.}
Training-time defenses optimize pretrained encoders or learnable prompts under perturbations. TeCoA~\cite{mao2023understanding} aligns adversarial features with ground-truth text embeddings, while FARE~\cite{schlarmann2024robustclip} uses frozen clean-image embeddings as label-free targets. PMG-AFT~\cite{wang2024pmg} applies pretrained-model regularization, LAAT~\cite{li2024laat} introduces language-driven anchors, and APT~\cite{li2024apt} adversarially trains textual prompts. GLADIATOR~\cite{dong2025stabilizing} stabilizes modality gaps and gradient norms through dual-modality fine-tuning; Comp-TGA~\cite{yu2026complementary} combines class-guided and reversed non-class-guided attention; and AGFT~\cite{cui2026agft} preserves cross-modal relationships through soft alignment and distribution consistency. UCAT~\cite{lu2026calibrating} aligns Dirichlet distributions for semantic preservation and confidence calibration, while LEAF~\cite{abad2026robustness} fine-tunes text encoders against textual perturbations. These methods require training data and may impair generalization, motivating test-time defenses.

\noindent\textbf{Test-Time Robustness.}
Test-time defenses follow three paradigms. \ding{182} \textit{Prompt tuning} adapts prompts per test sample. R-TPT~\cite{sheng2025r} combines textual prompt optimization via pointwise entropy minimization with reliability-weighted view ensembling, while TAPT~\cite{wang2025tapt} adapts visual and textual prompts through multi-view entropy minimization and prediction distribution alignment. \ding{183} \textit{Feature-space correction} refines visual representations without optimizing input perturbations. AOM~\cite{tong2025zero} applies one-step linear movement toward a Gaussian-noise-derived anchor. ATAC~\cite{su2026atac} and DBD~\cite{liu2026dbd} estimate recovery directions from augmentation-induced feature shifts, while T-VSS~\cite{jang2026tvss} learns corrections within a sample-specific subspace. \ding{184} \textit{Input-space counterattacks} optimize corrective input perturbations through a frozen visual encoder. TTC~\cite{xing2025clip} maximizes embedding displacement to escape falsely stable states. SCC~\cite{liu2025self} combines soft-prototype attraction, hardest-negative repulsion, and multi-view consistency. DOC~\cite{jiang2026doc} diversifies counterattacks through orthogonal gradient exploration and momentum. ET3~\cite{mirza2026provable} minimizes logit-derived energy through bounded input-space perturbations, while MAC~\cite{kim2026when} combines multi-view counterattacks with corruption-aware intensity weighting. Our method introduces a unified direction-aware objective combining semantic attraction and class-wise repulsion for iterative input correction.

%% file: sec/3_method.tex
\begin{table}[!t]
\centering
\caption{Most frequently used notations in this paper.}
\label{tab:notation}
\vspace{-1.0em}
\begingroup
\footnotesize
\setlength{\tabcolsep}{4pt}
\renewcommand{\arraystretch}{1.00}
\begin{tabular}{p{0.17\columnwidth}p{0.75\columnwidth}@{}}
\Xhline{1.2pt}
\textbf{Notation} & \textbf{Description}\\
\Xhline{1.2pt}
$f_{\theta},\,g_{\phi}$
& Frozen CLIP image and text encoders.\\
$\mathbf{x},\,\mathbf{x}_{\mathrm{adv}}$
& Clean and \textbf{adv}ersarial images.\\
$\mathbf{t}_k,\,\tilde{\mathbf{t}}_k$
& Text feature and text prototype of class $k$.\\
$\boldsymbol{\delta}_{\mathrm{adv}},\,
 \boldsymbol{\delta}_{\mathrm{cat}}$
& \textbf{Adv}ersarial and \textbf{c}ounter\textbf{at}tack perturbations.\\
$\epsilon_{\mathrm{adv}},\,\epsilon_{\mathrm{cat}}$
& \textbf{Adv}ersarial and \textbf{c}ounter\textbf{at}tack perturbation budgets.\\
$\mathbf{v}_i,\,\mathbf{z}_i$
& Augmented view and its visual feature.\\
$\mathbf{z}_{\mathrm{vis}},\,
 \mathbf{z}_{\mathrm{txt}}$
& \textbf{Vis}ual and \textbf{t}e\textbf{xt}ual semantic anchors.\\
$\mathbf{z}_{\mathrm{anc}}$
& Fused semantic \textbf{anc}hors.\\
$\mathbf{z}_{\mathrm{adv}},\,\mathbf{z}_{\mathrm{cat}}$
& \textbf{Adv}ersarial and \textbf{c}ounter\textbf{at}tacked representations.\\
$\mathsf{norm}[\mathbf{a}]$
& $\ell_2$-\textbf{norm}alization operator, defined as $\mathbf{a} / \|\mathbf{a}\|_2$.\\
\Xhline{1.2pt}
\end{tabular}
\endgroup
\vspace{-1.2em}
\end{table}

\vspace{-0.4em}
\section{Preliminaries}
\vspace{-0.4em}
\noindent\textbf{Zero-Shot Classification with CLIP.}
Let $f_{\theta}(\cdot)$ and $g_{\phi}(\cdot)$ denote CLIP's image and text encoders, with parameters $\theta$ and $\phi$, respectively. Given class names $\{c_k\}_{k=1}^{K}$, CLIP performs zero-shot classification by comparing image features with the corresponding class text features. For brevity, we define the $\ell_2$-normalization operator as $\mathsf{norm}[\mathbf{a}] = \mathbf{a} / \|\mathbf{a}\|_2$. Specifically, the normalized text feature for class $c_k$ is
\begin{equation}\label{eq:text_fea}
\mathbf{t}_k =
\mathsf{norm}
\left[g_{\phi}(T(c_k))\right],
\end{equation}
where $T(\cdot)$ is a text prompt template, such as ``a photo of [CLASS]''. For a test image $\mathbf{x}$, the cosine similarity between its image feature and the text feature of class $c_k$ is
\begin{equation}\label{eq:simi_score}
s_k(\mathbf{x}) =
\mathsf{norm}
\left[f_{\theta}(\mathbf{x})\right] \cdot \mathbf{t}_k^{\top}.
\end{equation}
The probability that image $\mathbf{x}$ belongs to class $c_k$ is obtained by applying the softmax function to the similarity scores:
\begin{equation}
p_k(\mathbf{x}) =
\frac{\exp \left(s_k(\mathbf{x})\right)}
{\sum_{j=1}^{K} \exp \left(s_j(\mathbf{x})\right)}.
\end{equation}
The predicted class is the one with the highest probability.

\noindent\textbf{Adversarial Attacks against CLIP.}
Given a clean image $\mathbf{x}$ with ground-truth label $\mathbf{y}$, an adversarial attack seeks a bounded perturbation that induces misclassification by maximizing the classification loss:
\begin{equation}
\boldsymbol{\delta}_{\mathrm{adv}}=\arg\max_{\|\boldsymbol{\delta}\|_p\leq \epsilon_{\mathrm{adv}}}\mathcal{L}\left(\mathbf{x}+\boldsymbol{\delta},~\mathbf{y}\right),
\end{equation}
where $\epsilon_{\mathrm{adv}}$ bounds the perturbation magnitude under the $\ell_p$-norm, and $\mathcal{L}$ measures the classification loss of the perturbed input with respect to $\mathbf{y}$. The resulting adversarial image is $\mathbf{x}_{\mathrm{adv}}=\mathbf{x}+\boldsymbol{\delta}_{\mathrm{adv}}$. For CLIP, this loss is based on image-text similarities, and maximizing it reduces the relative preference for the ground-truth class, causing misclassification. Table~\ref{tab:notation} summarizes frequently used notations.

\begin{figure}[t]
    \centering
    \includegraphics[width=\linewidth]{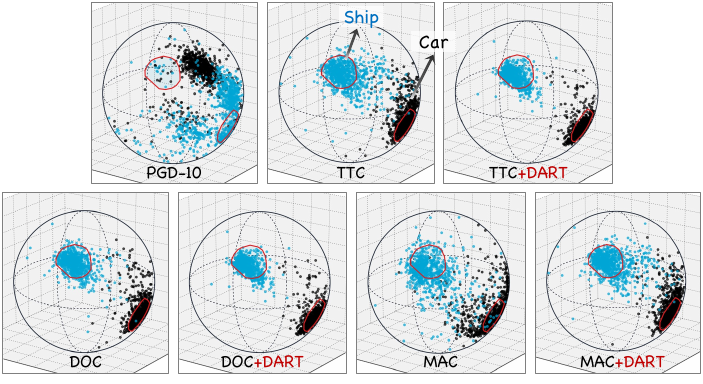}
    \vspace{-2.1em}
    \caption{Projected CLIP features on STL10 hypersphere. Red contours mark clean feature boundaries. PGD-10 shifts adversarial features away from them. TTC/DOC/MAC partially recover the features, but they remain dispersed without direction. Adding \ourmethod yields compact distributions aligned with the clean boundaries.}
    \label{fig:Limitation}
    \vspace{-1.5em}
\end{figure}
\vspace{-0.4em}
\section{Rethinking Test-Time Counterattacks}
\vspace{-0.4em}

\noindent\textbf{Existing Counterattack Paradigm.}
Test-time counterattack (TTC) methods~\cite{xing2025clip,kim2026when,liu2025scc,jiang2026doc} require neither ground-truth labels nor updates to model parameters. Given an adversarial input, they add a perturbation to move its representation away from the corrupted state. Following prior counterattack work~\cite{xing2025clip}, this process is formulated as
\begin{equation}~\label{eq:counterattack}
\boldsymbol{\delta}_{\mathrm{cat}}
=
\arg\max_{\|\boldsymbol{\delta}^{\prime}\|_p \leq \epsilon_{\mathrm{cat}}}
\left\|
\tilde{f}_{\theta}(\mathbf{x}_{\mathrm{adv}}+\boldsymbol{\delta}^{\prime})
-
\tilde{f}_{\theta}(\mathbf{x}_{\mathrm{adv}})
\right\|_2,
\end{equation}
where $\tilde{f}_{\theta}(\cdot)=\mathsf{norm}\left[f_{\theta}(\cdot)\right]$, $\boldsymbol{\delta}^{\prime}$ is a candidate counterattack perturbation, and $\epsilon_{\mathrm{cat}}$ is its $\ell_p$-norm budget. The optimizer $\boldsymbol{\delta}_{\mathrm{cat}}$ denotes the resulting counterattack perturbation.

\noindent\textbf{Nature of Counterattack on CLIP.}
To characterize this objective on CLIP representations, let $\mathbf{z}_{\mathrm{adv}}=\tilde{f}_{\theta}(\mathbf{x}_{\mathrm{adv}})$ and $\mathbf{z}_{\mathrm{cat}}=\tilde{f}_{\theta}(\mathbf{x}_{\mathrm{adv}}+\boldsymbol{\delta}_{\mathrm{cat}})$ denote the normalized features of the adversarial input and its counterattacked counterpart. Both lie on the unit hypersphere, where their Euclidean distance is determined by their angular separation:
\begin{equation}
\left\|\mathbf{z}_{\mathrm{cat}}-\mathbf{z}_{\mathrm{adv}}\right\|_2^2
=
2-2\mathbf{z}_{\mathrm{cat}}^{\top}\mathbf{z}_{\mathrm{adv}}
=
2-2\cos\theta,
\end{equation}
where $\theta$ is the angle between features. Thus, maximizing Equation~\eqref{eq:counterattack} encourages large angular displacement from the adversarial feature within the input-space perturbation budget. However, this displacement-only objective does not relate the counterattacked feature to class semantics.

\begin{figure*}[!t]
    \centering
    \includegraphics[width=\linewidth]{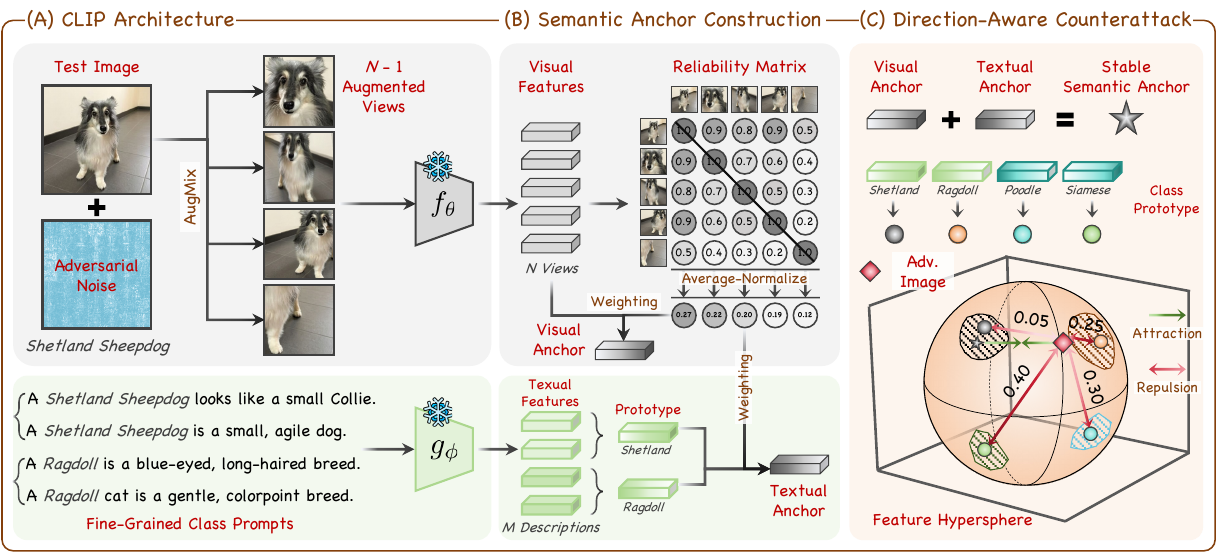}
    \vspace{-1.9em}
    \caption{Overview of \ourmethod. \textbf{\textcolor{brown}{(A)}} Frozen CLIP encoders extract visual features from the adversarial input and augmented views, along with textual features from fine-grained class descriptions. \textbf{\textcolor{brown}{(B)}} View reliability weights aggregate visual features and class predictions into complementary visual and textual anchors. \textbf{\textcolor{brown}{(C)}} The combined anchor provides semantic attraction, while class-conditioned textual repulsion discourages alignment with weakly supported classes. Together, these components guide input-space counterattacks toward recovery.}
    \label{fig:framework}
    \vspace{-1.5em}
\end{figure*}
\noindent\textbf{Limitation.}
Figure~\ref{fig:Limitation} shows that TTC, DOC, and MAC move adversarial features toward clean distributions, yet recovered features remain dispersed. This reveals a limitation of displacement-only objectives: displacement specifies neither a reliable semantic target nor class regions to avoid. Thus, large displacement cannot guarantee correct-class recovery and may leave features in incorrect semantic regions.

\noindent\textbf{Motivation.}
These limitations motivate explicit semantic guidance for counterattacks. Recovery should attract representations toward a reliable clean-domain target while repelling them from unsupported classes. We therefore propose \ourmethod, combining a stable semantic anchor with confidence-weighted textual repulsion. Within input-space counterattack optimization, these signals guide representations from adversarial states toward reliable regions.

\vspace{-0.4em}
\section{Proposed Method}\label{sec:method}
\vspace{-0.4em}
Our method includes two modules: \textit{1) Semantic Anchor-Guided Attraction} combines transformation-consistent visual and fine-grained textual features into a stable anchor that attracts counterattacked representations. \textit{2) Class-Conditioned Textual Repulsion} upweights classes with lower confidence. Together, they augment the original displacement-only objective to iteratively optimize corrective input perturbations through the frozen visual encoder (Figure~\ref{fig:framework}).

\vspace{-0.2em}
\subsection{Semantic Anchor-Guided Attraction}
\vspace{-0.2em}
Because the clean feature $f_{\theta}(\mathbf{x})$ is unavailable at test time, we combine transformation-consistent visual features and fine-grained textual class features into a semantic anchor approximating the clean-domain representation.
For a test input $\mathbf{x}_{\mathrm{adv}}$, we construct $N$ views: the original input and $N-1$ augmented views:
$\{\mathbf{v}_i\}_{i=1}^{N}
=
\{\mathbf{x}_{\mathrm{adv}}\}
\cup
\{\mathcal{T}_i(\mathbf{x}_{\mathrm{adv}})\}_{i=1}^{N-1}$,
where $\mathcal{T}_i$ denotes a stochastic image transformation from AugMix~\cite{hendrycks2019augmix}. We extract the corresponding normalized visual features $\mathbf{z}_i=\mathsf{norm} \left[f_{\theta}(\mathbf{v}_i)\right]$. Inspired by~\cite{sheng2025r}, we estimate each view's reliability from its agreement with the other views and convert the scores into normalized weights:
\begin{equation}
r_i =
\frac{1}{N-1}
\sum\limits_{j\neq i}\mathbf{z}_i^{\top}\mathbf{z}_j,~~
w_i =
\frac{\exp(r_i/\tau_v)}
{\sum\nolimits_{j=1}^{N}\exp(r_j/\tau_v)},
\label{eq:view_reliability}
\end{equation}
where $\tau_v=0.07$ is the temperature. Greater inter-view agreement yields larger weights. Reliability-weighted feature aggregation produces the visual anchor:
\begin{equation}\label{eq:vis_achor}
\mathbf{z}_{\mathrm{vis}}
=
\mathsf{norm}
\left[
\sum\nolimits_{i=1}^{N}w_i \mathbf{z}_i
\right].
\end{equation}
This aggregation limits inconsistent views' influence and dependence on individual transformations, providing a stable visual reference for recovery.
To incorporate fine-grained class semantics, large language model generates $M$ descriptions $\{\tilde{c}_{k,m}\}_{m=1}^{M}$ per class $k$ offline. These are encoded by the frozen CLIP text encoder. Text prototype for class $k$ is
\begin{equation}
\tilde{\mathbf{t}}_k=
\mathsf{norm}
\left[
\frac{1}{M}
\sum\nolimits_{m=1}^{M}g_{\phi}(\tilde{c}_{k,m})
\right].
\end{equation}
For each augmented view $\mathbf{v}_i$, we compute its class distribution in the CLIP feature space:
\begin{equation}
p_i(k)=
\frac{\exp(\mathbf{z}_i^{\top}\tilde{\mathbf{t}}_k/\tau_t)}
{\sum\nolimits_{j=1}^{K}\exp(\mathbf{z}_i^{\top}\tilde{\mathbf{t}}_j/\tau_t)},
\end{equation}
where $\tau_t=0.07$ controls the sharpness of the distribution. We aggregate predictions across views using the reliability weights from Equation~\eqref{eq:view_reliability}:
\begin{equation}
q_k=\sum\nolimits_{i=1}^{N}w_i p_i(k).
\end{equation}
Hence, the textual semantic anchor can be defined as
\begin{equation}
\mathbf{z}_{\mathrm{txt}}
=
\mathsf{norm}
\left[
\sum\nolimits_{k=1}^{K}q_k \tilde{\mathbf{t}}_k
\right].
\end{equation}
Here, $q_k$ is the label-free aggregate confidence for class $k$, estimated from the agreement between augmented visual features and fine-grained textual prototypes. Weighting the text prototypes by $q_k$ captures semantic information supported across views without relying on a single class prediction.
Finally, we combine the visual and textual semantic anchors into a stable semantic anchor:
\begin{equation}
\mathbf{z}_{\mathrm{anc}}
=
\operatorname{sg}
\left[
\mathsf{norm}
\left[
(1-\beta)~\mathbf{z}_{\mathrm{vis}}
+
\beta~\mathbf{z}_{\mathrm{txt}}
\right]
\right],
\end{equation}
where $\beta=0.5$ balances contributions, and $\operatorname{sg}[\cdot]$ denotes stop-gradient. The visual anchor captures instance-specific content across transformations, while the textual anchor supplies class semantics. Together, they approximate the unavailable clean representation. Computed before and detached from counterattack optimization, $\mathbf{z}_{\mathrm{anc}}$ remains fixed.

\vspace{-0.2em}
\subsection{Class-Conditioned Textual Repulsion}
\vspace{-0.2em}
To discourage the counterattacked representation from drifting toward incorrect fine-grained categories, we introduce a class-conditioned textual repulsion term. We assign larger weights to classes with lower aggregated confidence:
\begin{equation}
\alpha_k=
\frac{1-q_k}
{\sum\nolimits_{j=1}^{K}(1-q_j)}.
\end{equation}
The textual repulsion term is then defined as
\begin{equation}
\mathcal{R}_{\mathrm{txt}}
=
-\log
\left[
\sum\limits_{k=1}^{K}
\alpha_k
\exp
\left(
- \|\mathbf{z}_{\mathrm{cat}}-\tilde{\mathbf{t}}_k\|_2 / \tau_{u}
\right)
\right],
\end{equation}
where $\tau_{u}=0.07$ controls the strength of repulsion. Since $\alpha_k$ is larger for classes with lower aggregated confidence $q_k$, maximizing $\mathcal{R}_{\mathrm{txt}}$ encourages $\mathbf{z}_{\mathrm{cat}}$ to move away from weakly supported fine-grained classes without directing it toward any single class. This term suppresses semantically unsupported directions during counterattack optimization.

\vspace{-0.2em}
\subsection{Direction-Aware Counterattack Optimization}
\vspace{-0.2em}
Given a candidate counterattack perturbation $\boldsymbol{\delta}^{\prime}$, the resulting representation is
$
\mathbf{z}_{\mathrm{cat}}
=
\mathsf{norm}
\left[
f_{\theta}\left(
\mathbf{x}_{\mathrm{adv}}+\boldsymbol{\delta}^{\prime}
\right)
\right].
$
Most counterattack objectives move representations away from potentially corrupted states without specifying a recovery direction. To address this limitation, we optimize $\boldsymbol{\delta}^{\prime}$ with the following direction-aware objective:
\begin{equation}\label{eq:objective}
\begin{aligned}
\boldsymbol{\delta}_{\mathrm{cat}}
=
\arg\max_{\boldsymbol{\delta}^{\prime}}
\quad &
\left\|\mathbf{z}_{\mathrm{cat}}-\mathbf{z}_{\mathrm{adv}}\right\|_2
-
\lambda_1
\left\|\mathbf{z}_{\mathrm{cat}}-\mathbf{z}_{\mathrm{anc}}\right\|_2
\\
&+
\lambda_2\mathcal{R}_{\mathrm{txt}}
\quad
\mathrm{s.t.}
\quad
\|\boldsymbol{\delta}^{\prime}\|_p
\leq
\epsilon_{\mathrm{cat}},
\end{aligned}
\end{equation}
where $\lambda_1$ and $\lambda_2$ are balance parameters. The first term repels the representation from the corrupted state, the second attracts it toward the clean-domain proxy $\mathbf{z}_{\mathrm{anc}}$, and the third discourages alignment with weakly supported classes. Together, they guide recovery toward a reliable semantic region, avoiding unsupported classes.
\vspace{-0.2em}
\subsection{Summary}
\vspace{-0.2em}
\noindent\textbf{Counterattack Optimization.}
As a plug-and-play module, \ourmethod replaces the counterattack objectives of TTC~\cite{xing2025clip}, DOC~\cite{jiang2026doc}, and MAC~\cite{kim2026when} with Equation~\eqref{eq:objective}. Perturbation initialization, optimization updates, gating, multi-view processing, and all other modules remain unchanged.
Starting from $\boldsymbol{\delta}_0$, optimization maximizes $\mathcal{J}$ under the perturbation constraint via projected sign-gradient ascent:
\begin{equation}
\boldsymbol{\delta}_{s+1}
=
\Pi_{\|\boldsymbol{\delta}\|_{\infty}\leq\epsilon_{\mathrm{cat}}}
\left[
\boldsymbol{\delta}_{s}
+
\eta\,
\operatorname{sign}
\left(
\nabla_{\boldsymbol{\delta}}
\mathcal{J}(\boldsymbol{\delta}_{s})
\right)
\right],
\end{equation}
where $\eta$ is the step size, $\Pi$ projects onto the allowed perturbation set, and $\mathcal{J}$ is defined in Equation~\eqref{eq:objective}. This illustrates maximization; actual updates remain method-specific, including orthogonal exploration and momentum in DOC.
Let $\tilde{\boldsymbol{\delta}}_{\mathrm{cat}}$ denote the perturbation after processing, including TTC gating and iteration weighting or MAC corruption-aware view weighting. The corrected input or view is
\begin{equation}
\mathbf{u}
=
\mathbf{u}_{\mathrm{adv}}
+
\tilde{\boldsymbol{\delta}}_{\mathrm{cat}}.
\end{equation}

\noindent\textbf{Model Inference.}
Each corrected input or view $\mathbf{u}_i$ is encoded by the frozen CLIP image encoder and compared with the normalized text feature $\mathbf{t}_k$ of the class prompt:
\begin{equation}
s_k(\mathbf{u}_i)
=
\mathsf{norm}
\left[f_{\theta}(\mathbf{u}_i)\right]^{\top}
\mathbf{t}_k.
\end{equation}
The score measures cosine similarity between features. Following the original inference procedures, TTC and DOC use single-view scores, whereas MAC averages scores across counterattacked views. The final prediction is
\begin{equation}
\hat{y}
=
\arg\max_k \bar{s}_k,
\end{equation}
where $\bar{s}_k=s_k(\mathbf{u}_1)$ for TTC and DOC, and $\bar{s}_k=\frac{1}{N}\sum_{i=1}^{N}s_k(\mathbf{u}_i)$ for MAC. All CLIP encoder parameters remain frozen throughout optimization and inference.

%% file: sec/4-exper.tex
\begin{table*}[!t]
\caption{\textbf{Fine-Grained:} Classification accuracy (\%) on clean (Acc.) and adversarial (Rob.) images under 10-step PGD attack (\(\epsilon_{\mathrm{adv}}=1/255\)) across sixteen datasets. The last column reports differences from CLIP for the best framework with \ourmethod, selected per metric.}
\vspace{-0.9em}
\centering
\resizebox{\textwidth}{!}{%
\setlength{\tabcolsep}{4.0pt}
\renewcommand{\arraystretch}{0.95}
\begin{tabular}{
l|c|c|cccc|cccc:cc:cc:cc|r}
\Xhline{1.1pt}
\rowcolor{gray!10}
&
&
&
\multicolumn{4}{c|}{\textbf{Adversarial Finetuning}}
&
\multicolumn{10}{c|}{\textbf{Test-time Defence}}
&
\\
\cline{4-7}\cline{8-17}

\rowcolor{gray!10}
\multirow{-2}{*}{\textbf{Dataset}}
&
\multirow{-2}{*}{\textbf{Metric}}
&
\multirow{-2}{*}{CLIP}
&
CLIP-FT & TeCoA & PMG-AFT & FARE
&
RN & Anti-adv & HD & SCC & TTC & \multicolumn{1}{c}{\color{red}+ \ourmethod} & DOC & \color{red}+ \ourmethod & MAC & \color{red}+ \ourmethod
&
\multirow{-2}{*}{\textbf{Imp.}}
\\
\Xhline{1.1pt}
\cellcolor{white} & Rob. & 0.74 & 3.34 & 33.61 & 40.66 & 19.65 & 2.01 & 12.39 & 17.22 & 59.18 & 28.75 &\cellcolor{lightyellow}42.15 & 35.95 &\cellcolor{lightyellow}53.91 & 66.86 &\cellcolor{lightyellow}\textbf{77.12} &\cellcolor{impgreen}\color{red}+76.38 \\
\multirow{-2}{*}{CIFAR10} & Acc. & 85.12 & 84.90 & 64.61 & 70.69 & 74.44 & 81.18 & 83.52 & 78.23 & 82.24 & 81.18 &\cellcolor{lightyellow}81.25 & 80.94 &\cellcolor{lightyellow}80.96 & 78.03 &\cellcolor{lightyellow}79.96 &\cellcolor{impgreen}\color{black}-3.87 \\
\hline
\cellcolor{white} & Rob. & 0.26 & 0.90 & 18.95 & 22.52 & 11.40 & 0.67 & 5.73 & 3.86 & 32.09 & 14.31 &\cellcolor{lightyellow}26.04 & 18.61 &\cellcolor{lightyellow}34.00 & 41.77 &\cellcolor{lightyellow}\textbf{52.00} &\cellcolor{impgreen}\color{red}+51.74 \\
\multirow{-2}{*}{CIFAR100} & Acc. & 57.14 & 59.51 & 35.96 & 40.32 & 46.67 & 56.34 & 53.95 & 52.86 & 55.21 & 56.34 &\cellcolor{lightyellow}56.08 & 56.30 &\cellcolor{lightyellow}56.28 & 50.93 &\cellcolor{lightyellow}48.71 &\cellcolor{impgreen}\color{black}-0.86 \\
\hline
\cellcolor{white} & Rob. & 11.00 & 12.73 & 70.08 & 73.08 & 59.06 & 16.23 & 37.42 & 39.02 & 90.50 & 76.70 &\cellcolor{lightyellow}87.00 & 81.10 &\cellcolor{lightyellow}92.30 & 90.34 &\cellcolor{lightyellow}\textbf{95.21} &\cellcolor{impgreen}\color{red}+84.21 \\
\multirow{-2}{*}{STL10} & Acc. & 96.40 & 94.49 & 87.40 & 88.56 & 91.72 & 95.85 & 95.45 & 89.50 & 95.62 & 95.85 &\cellcolor{lightyellow}95.79 & 95.79 &\cellcolor{lightyellow}95.78 & 95.58 &\cellcolor{lightyellow}94.96 &\cellcolor{impgreen}\color{black}-0.61 \\
\hline
\cellcolor{white} & Rob. & 1.15 & 0.93 & 18.89 & 21.43 & 14.00 & 1.77 & 8.67 & 6.63 & 49.77 & 38.41 &\cellcolor{lightyellow}57.06 & 43.42 &\cellcolor{lightyellow}\textbf{62.76} & 43.28 &\cellcolor{lightyellow}57.88 &\cellcolor{impgreen}\color{red}+61.61 \\
\multirow{-2}{*}{ImageNet} & Acc. & 59.69 & 54.24 & 34.89 & 36.12 & 48.79 & 59.34 & 54.27 & 54.54 & 56.03 & 49.39 &\cellcolor{lightyellow}52.90 & 47.65 &\cellcolor{lightyellow}53.24 & 55.40 &\cellcolor{lightyellow}55.39 &\cellcolor{impgreen}\color{black}-4.30 \\
\hline
\cellcolor{white} & Rob. & 14.67 & 14.21 & 55.51 & 61.08 & 50.74 & 18.90 & 34.81 & 31.53 & 77.25 & 65.78 &\cellcolor{lightyellow}81.09 & 69.52 &\cellcolor{lightyellow}\textbf{84.99} & 70.87 &\cellcolor{lightyellow}80.14 &\cellcolor{impgreen}\color{red}+70.32 \\
\multirow{-2}{*}{Caltech101} & Acc. & 85.66 & 83.63 & 71.68 & 75.45 & 80.95 & 86.61 & 84.02 & 82.33 & 86.44 & 86.53 &\cellcolor{lightyellow}86.52 & 86.60 &\cellcolor{lightyellow}86.60 & 76.95 &\cellcolor{lightyellow}78.85 &\cellcolor{impgreen}\color{black}+0.94 \\
\hline
\cellcolor{white} & Rob. & 8.47 & 6.76 & 43.19 & 45.91 & 38.79 & 11.33 & 25.36 & 23.48 & 72.88 & 60.11 &\cellcolor{lightyellow}79.69 & 65.67 &\cellcolor{lightyellow}84.07 & 73.90 &\cellcolor{lightyellow}\textbf{84.68} &\cellcolor{impgreen}\color{red}+76.21 \\
\multirow{-2}{*}{Caltech256} & Acc. & 81.72 & 78.53 & 61.14 & 62.24 & 73.32 & 81.25 & 79.38 & 79.12 & 81.16 & 79.66 &\cellcolor{lightyellow}82.86 & 81.39 &\cellcolor{lightyellow}82.89 & 81.72 &\cellcolor{lightyellow}82.57 &\cellcolor{impgreen}\color{black}+1.17 \\
\hline
\cellcolor{white} & Rob. & 1.04 & 2.10 & 38.35 & 41.18 & 31.07 & 1.86 & 20.42 & 12.04 & 76.67 & 57.87 &\cellcolor{lightyellow}83.65 & 68.19 &\cellcolor{lightyellow}\textbf{88.23} & 64.79 &\cellcolor{lightyellow}80.92 &\cellcolor{impgreen}\color{red}+87.19 \\
\multirow{-2}{*}{OxfordPets} & Acc. & 87.44 & 84.14 & 62.12 & 65.88 & 79.37 & 87.41 & 80.62 & 80.91 & 86.48 & 83.35 &\cellcolor{lightyellow}85.83 & 83.35 &\cellcolor{lightyellow}85.36 & 84.52 &\cellcolor{lightyellow}85.31 &\cellcolor{impgreen}\color{black}-1.61 \\
\hline
\cellcolor{white} & Rob. & 1.14 & 0.54 & 21.94 & 23.43 & 17.14 & 1.52 & 7.16 & 7.29 & 54.59 & 39.14 &\cellcolor{lightyellow}61.65 & 47.29 &\cellcolor{lightyellow}\textbf{66.47} & 44.35 &\cellcolor{lightyellow}57.80 &\cellcolor{impgreen}\color{red}+65.33 \\
\multirow{-2}{*}{Flowers102} & Acc. & 65.46 & 53.37 & 36.80 & 37.00 & 47.98 & 64.62 & 62.66 & 58.22 & 64.16 & 64.16 &\cellcolor{lightyellow}62.32 & 64.03 &\cellcolor{lightyellow}64.34 & 61.07 &\cellcolor{lightyellow}60.34 &\cellcolor{impgreen}\color{black}-1.12 \\
\hline
\cellcolor{white} & Rob. & 0.00 & 0.00 & 2.49 & 2.22 & 1.35 & 0.00 & 1.27 & 1.26 & 17.40 & 13.77 &\cellcolor{lightyellow}21.87 & 16.23 &\cellcolor{lightyellow}\textbf{22.47} & 11.37 &\cellcolor{lightyellow}17.76 &\cellcolor{impgreen}\color{red}+22.47 \\
\multirow{-2}{*}{Aircraft} & Acc. & 20.10 & 14.04 & 5.31 & 5.55 & 10.86 & 19.25 & 15.88 & 16.36 & 17.61 & 18.00 &\cellcolor{lightyellow}18.33 & 17.25 &\cellcolor{lightyellow}17.97 & 15.84 &\cellcolor{lightyellow}15.51 &\cellcolor{impgreen}\color{black}-1.77 \\
\hline
\cellcolor{white} & Rob. & 0.02 & 0.06 & 8.76 & 11.65 & 6.75 & 0.16 & 4.40 & 2.71 & 43.24 & 33.01 &\cellcolor{lightyellow}\textbf{62.98} & 37.87 &\cellcolor{lightyellow}60.32 & 36.11 &\cellcolor{lightyellow}54.74 &\cellcolor{impgreen}\color{red}+62.96 \\
\multirow{-2}{*}{Cars} & Acc. & 52.02 & 42.11 & 20.91 & 25.44 & 38.68 & 52.14 & 36.21 & 44.28 & 51.19 & 48.16 &\cellcolor{lightyellow}55.39 & 48.19 &\cellcolor{lightyellow}50.58 & 52.73 &\cellcolor{lightyellow}49.65 &\cellcolor{impgreen}\color{black}+3.37 \\
\hline
\cellcolor{white} & Rob. & 1.14 & 0.94 & 19.39 & 22.58 & 14.91 & 1.72 & 8.05 & 6.40 & 53.27 & 41.52 &\cellcolor{lightyellow}59.34 & 47.25 &\cellcolor{lightyellow}\textbf{65.33} & 48.88 &\cellcolor{lightyellow}62.52 &\cellcolor{impgreen}\color{red}+64.19 \\
\multirow{-2}{*}{SUN397} & Acc. & 58.50 & 55.73 & 36.69 & 37.98 & 52.42 & 59.69 & 56.00 & 53.17 & 58.25 & 55.13 &\cellcolor{lightyellow}56.25 & 54.50 &\cellcolor{lightyellow}57.20 & 57.32 &\cellcolor{lightyellow}57.55 &\cellcolor{impgreen}\color{black}-0.95 \\
\hline
\cellcolor{white} & Rob. & 0.04 & 0.03 & 1.78 & 2.12 & 0.85 & 0.06 & 0.67 & 0.47 & 9.41 & 7.09 &\cellcolor{lightyellow}14.83 & 8.55 &\cellcolor{lightyellow}\textbf{15.65} & 6.69 &\cellcolor{lightyellow}11.07 &\cellcolor{impgreen}\color{red}+15.61 \\
\multirow{-2}{*}{Country211} & Acc. & 15.25 & 12.07 & 4.75 & 4.64 & 9.26 & 14.80 & 11.58 & 11.72 & 13.36 & 13.08 &\cellcolor{lightyellow}13.71 & 12.90 &\cellcolor{lightyellow}13.71 & 11.81 &\cellcolor{lightyellow}10.01 &\cellcolor{impgreen}\color{black}-1.54 \\
\hline
\cellcolor{white} & Rob. & 0.70 & 0.42 & 13.90 & 18.57 & 11.65 & 1.20 & 13.12 & 8.03 & 65.39 & 57.84 &\cellcolor{lightyellow}83.53 & 61.60 &\cellcolor{lightyellow}\textbf{86.96} & 62.20 &\cellcolor{lightyellow}79.20 &\cellcolor{impgreen}\color{red}+86.26 \\
\multirow{-2}{*}{Food101} & Acc. & 83.88 & 64.86 & 29.98 & 36.61 & 55.31 & 83.44 & 75.81 & 80.30 & 82.13 & 82.18 &\cellcolor{lightyellow}83.02 & 82.11 &\cellcolor{lightyellow}83.01 & 79.64 &\cellcolor{lightyellow}76.57 &\cellcolor{impgreen}\color{black}-0.86 \\
\hline
\cellcolor{white} & Rob. & 0.03 & 0.04 & 11.96 & 12.60 & 10.67 & 0.15 & 2.15 & 4.57 & 20.64 & 12.19 &\cellcolor{lightyellow}18.22 & 14.91 &\cellcolor{lightyellow}19.01 & 21.67 &\cellcolor{lightyellow}\textbf{22.22} &\cellcolor{impgreen}\color{red}+22.19 \\
\multirow{-2}{*}{EuroSAT} & Acc. & 42.59 & 27.64 & 16.58 & 18.53 & 21.88 & 53.24 & 36.78 & 39.08 & 41.69 & 53.24 &\cellcolor{lightyellow}50.57 & 53.09 &\cellcolor{lightyellow}53.06 & 28.80 &\cellcolor{lightyellow}26.21 &\cellcolor{impgreen}\color{black}+10.47 \\
\hline
\cellcolor{white} & Rob. & 2.98 & 2.39 & 17.61 & 14.95 & 15.64 & 3.71 & 5.62 & 11.63 & 34.57 & 27.32 &\cellcolor{lightyellow}40.85 & 31.60 &\cellcolor{lightyellow}\textbf{42.45} & 30.48 &\cellcolor{lightyellow}39.68 &\cellcolor{impgreen}\color{red}+39.47 \\
\multirow{-2}{*}{DTD} & Acc. & 40.64 & 36.49 & 25.16 & 21.76 & 32.07 & 37.96 & 38.92 & 34.89 & 37.34 & 36.98 &\cellcolor{lightyellow}37.39 & 36.81 &\cellcolor{lightyellow}37.61 & 36.22 &\cellcolor{lightyellow}37.55 &\cellcolor{impgreen}\color{black}-3.03 \\
\hline
\cellcolor{white} & Rob. & 0.08 & 1.11 & 48.24 & 46.18 & 16.23 & 0.41 & 4.97 & 44.74 & 69.99 & 52.85 &\cellcolor{lightyellow}\textbf{77.52} & 60.61 &\cellcolor{lightyellow}74.87 & 51.87 &\cellcolor{lightyellow}57.20 &\cellcolor{impgreen}\color{red}+77.44 \\
\multirow{-2}{*}{PCAM} & Acc. & 52.02 & 47.21 & 49.96 & 50.03 & 52.54 & 52.73 & 52.49 & 50.38 & 54.41 & 52.73 &\cellcolor{lightyellow}53.11 & 52.81 &\cellcolor{lightyellow}52.98 & 55.33 &\cellcolor{lightyellow}60.13 &\cellcolor{impgreen}\color{black}+8.11 \\
\Xhline{1.1pt}
\cellcolor{white} & Rob. & 2.70 & 2.91 & 26.54 & 28.76 & 20.00 & 3.86 & 12.01 & 13.81 & 51.68 & 39.17 &\cellcolor{lightyellow}56.09 & 44.27 &\cellcolor{lightyellow}\textbf{59.61} & 47.84 &\cellcolor{lightyellow}58.13 &\cellcolor{impgreen}\color{red}+56.91 \\
\multirow{-2}{*}{\textbf{Average}} & Acc. & 61.51 & 55.80 & 40.25 & 42.30 & 51.02 & 61.61 & 57.35 & 56.62 & 60.21 & 59.75 &\cellcolor{lightyellow}60.71 & 59.61 &\cellcolor{lightyellow}60.72 & 57.62 &\cellcolor{lightyellow}57.45 &\cellcolor{impgreen}\color{black}-0.79 \\
\Xhline{1.1pt}
\end{tabular}}
\label{tab:fine_grained_datasets}
\vspace{-1.5em}
\end{table*}
\vspace{-0.4em}
\section{Experiments}
\label{sec:experiments}
\vspace{-0.4em}
\subsection{Experiment Setup}
\vspace{-0.2em}
\noindent\textbf{Datasets.}
We evaluate on sixteen public datasets spanning diverse visual domains: general object recognition (CIFAR10~\cite{krizhevsky2012imagenet}, CIFAR100~\cite{krizhevsky2012imagenet}, STL10~\cite{coates2011analysis}, ImageNet~\cite{deng2009imagenet}, Caltech101~\cite{fei2006one}, and Caltech256~\cite{griffin2008learning}); fine-grained recognition (OxfordPets~\cite{parkhi2012cats}, Flowers102~\cite{nilsback2008automated}, Food101~\cite{bossard2014food}, StanfordCars~\cite{krause20133d}, and FGVCAircraft~\cite{maji2013fine}); scene and geographic recognition (SUN397~\cite{xiao2010sun} and Country211~\cite{radford2021learning}); and specialized domains (EuroSAT~\cite{helber2019eurosat}, DTD~\cite{cimpoi2014describing}, and PCAM~\cite{ehteshami2017diagnostic}). To assess adversarial robustness under distribution shifts, we also evaluate on four out-of-distribution (OOD) ImageNet variants: ImageNetV2~\cite{recht2019imagenet}, ImageNet-Sketch~\cite{wang2019learning}, ImageNet-A~\cite{hendrycks2021natural}, and ImageNet-R~\cite{hendrycks2021many}.

\noindent\textbf{Baselines.}
We compare against three groups of baselines, with vanilla CLIP~\cite{radford2021learning} serving as the zero-shot reference. The first group consists of fine-tuning methods: CLIP-FT, TeCoA~\cite{mao2023understanding}, PMG-AFT~\cite{wang2024pmg}, and FARE~\cite{schlarmann2024robustclip}. Following the fine-tuning protocol in TTC~\cite{xing2025clip}, we train CLIP-FT on TinyImageNet images. The second group consists of parameter-free test-time defenses. RN applies random perturbations as a reference; Anti-adv~\cite{alfarra2022combating} generates test-time perturbations to increase classifier confidence; and HD~\cite{wu2021attacking} performs counterattacks by increasing the cross-entropy loss over candidate classes. The third group consists of test-time counterattack methods: SCC~\cite{liu2025self}, TTC~\cite{xing2025clip}, DOC~\cite{jiang2026doc}, and MAC~\cite{kim2026when}. To evaluate compatibility across counterattack mechanisms, we replace the original counterattack objectives in TTC, DOC, and MAC with our proposed objective, yielding the corresponding +~\ourmethod variants.

\noindent\textbf{Implementation Details.}
We use CLIP ViT-B/32~\cite{radford2021learning} as the backbone with the handcrafted prompt templates provided by CLIP. Following R-TPT~\cite{sheng2025r}, we use $N=64$ views, comprising the original input and $N-1$ AugMix~\cite{hendrycks2019augmix} views. Following~\cite{zhu2026enhancing}, we use $M=50$ descriptions per class from~\cite{pratt2023does} and supplement classes with fewer descriptions using \llmname{GPT-6.1 Sol}. We set $\tau_v=\tau_t=\tau_u=0.07$, $\beta=0.5$, $\lambda_1=3$, and $\lambda_2=0.5$. We evaluate adversarial robustness primarily using 10-step PGD attacks~\cite{madry2017towards} with $\epsilon_{\mathrm{adv}}=1/255$. We additionally evaluate 10-step CW attacks~\cite{carlini2017towards} and AutoAttack~\cite{croce2020reliable} at the same budget, and assess robustness under a larger budget of $\epsilon_{\mathrm{adv}}=4/255$ using 10-step PGD and CW attacks. We replace only the counterattack objective and retain all other settings and procedures of each baseline. We use a batch size of 128 and conduct all experiments on NVIDIA RTX 3090 GPUs. Additional implementation details are provided in \textbf{Appendix}~\ref{apxsec:Implementation}.

\begin{table*}[!t]
\caption{\textbf{OOD:} Classification accuracy (\%) on clean images (Acc.) and adversarial images (Rob.) under 10-step PGD attack ($\epsilon_{\mathrm{adv}}=1/255$) across four ImageNet-OOD datasets. Imp. reports differences from CLIP for the best framework with \ourmethod, selected per metric.}
\vspace{-0.9em}
\centering
\resizebox{\textwidth}{!}{%
\setlength{\tabcolsep}{3.5pt}
\renewcommand{\arraystretch}{0.95}
\footnotesize
\begin{tabular}{c|cc|cc|cc:cc|cc:cc|cc:cc|cc}
\Xhline{1.1pt}
\rowcolor{gray!10}
 & \multicolumn{2}{c|}{\textbf{CLIP}} & \multicolumn{2}{c|}{\textbf{SCC}} & \multicolumn{2}{c:}{\textbf{TTC}} & \multicolumn{2}{c|}{\textcolor{red}{+\ourmethod}} & \multicolumn{2}{c:}{\textbf{DOC}} & \multicolumn{2}{c|}{\textcolor{red}{+\ourmethod}} & \multicolumn{2}{c:}{\textbf{MAC}} & \multicolumn{2}{c|}{\textcolor{red}{+\ourmethod}} & \multicolumn{2}{c}{\cellcolor{impgreen}\textbf{Imp.}} \\
\rowcolor{gray!10}
 \multirow{-2}{*}{\textbf{Dataset}} & Rob. & Acc. & Rob. & Acc. & Rob. & Acc. & Rob. & Acc. & Rob. & Acc. & Rob. & Acc. & Rob. & Acc. & Rob. & Acc. & \cellcolor{impgreen}Rob. & \cellcolor{impgreen}Acc. \\
\Xhline{1.1pt}
ImageNet-A & 0.08 & 29.77 & 20.84 & 27.64 & 15.00 & 29.20 & 28.67 & 29.96 & 17.85 & 28.89 & \textbf{35.00} & 29.01 & 15.79 & 26.12 & 20.69 & 27.79 & \cellcolor{impgreen}+34.92 & \cellcolor{impgreen}+0.19 \\
ImageNet-V2 & 1.77 & 54.82 & 40.97 & 47.77 & 34.16 & 48.76 & 52.59 & 51.27 & 38.94 & 47.88 & \textbf{58.85} & 51.64 & 39.91 & 51.20 & 45.70 & 54.64 & \cellcolor{impgreen}+57.08 & \cellcolor{impgreen}-0.18 \\
ImageNet-R & 5.85 & 66.30 & 56.99 & 61.96 & 48.68 & 62.11 & 65.17 & 63.88 & 53.33 & 61.42 & \textbf{70.41} & 64.25 & 54.42 & 63.43 & 58.09 & 65.44 & \cellcolor{impgreen}+64.56 & \cellcolor{impgreen}-0.86 \\
ImageNet-Sketch & 1.95 & 40.81 & 36.60 & 36.56 & 33.36 & 35.21 & 43.22 & 36.66 & 35.73 & 34.05 & \textbf{46.48} & 36.78 & 30.62 & 37.70 & 32.24 & 38.86 & \cellcolor{impgreen}+44.53 & \cellcolor{impgreen}-1.95 \\
\Xhline{1.1pt}
\textbf{AVG.} & 2.41 & 47.93 & 38.85 & 43.48 & 32.80 & 43.82 & 47.41 & 45.44 & 36.46 & 43.06 & \textbf{52.69} & 45.42 & 35.19 & 44.61 & 39.18 & 46.68 & \cellcolor{impgreen}+50.27 & \cellcolor{impgreen}-0.70 \\
\Xhline{1.1pt}
\end{tabular}}
\label{tab:imagenet-ood}
\vspace{-0.70em}
\end{table*}
\begin{table*}[!t]
\caption{\textbf{Attack Strengths:} Classification results (\%) under 10-step PGD and CW attacks ($\epsilon_{\mathrm{adv}}=4/255$) across sixteen datasets.}
\vspace{-0.9em}
\centering
\resizebox{\textwidth}{!}{%
\setlength{\tabcolsep}{5.5pt}
\renewcommand{\arraystretch}{0.95}
\begin{tabular}{c|r|cccccccccccccccc|c}
\Xhline{1.1pt}
\rowcolor{gray!10}
\textbf{Method} & \multicolumn{1}{c|}{\textbf{Metric}} & \rotatebox{68}{\footnotesize \textbf{CIFAR10}} & \rotatebox{68}{\footnotesize \textbf{CIFAR100}} & \rotatebox{68}{\footnotesize \textbf{STL10}} & \rotatebox{68}{\footnotesize \textbf{ImageNet}} & \rotatebox{68}{\footnotesize \textbf{Caltech101}} & \rotatebox{68}{\footnotesize \textbf{Caltech256}} & \rotatebox{68}{\footnotesize \textbf{OxfordPets}} & \rotatebox{68}{\footnotesize \textbf{Flowers102}} & \rotatebox{68}{\footnotesize \textbf{Aircraft}} & \rotatebox{68}{\footnotesize \textbf{Cars}} & \rotatebox{68}{\footnotesize \textbf{SUN397}} & \rotatebox{68}{\footnotesize \textbf{Country211}} & \rotatebox{68}{\footnotesize \textbf{Food101}} & \rotatebox{68}{\footnotesize \textbf{EuroSAT}} & \rotatebox{68}{\footnotesize \textbf{DTD}} & \rotatebox{68}{\footnotesize \textbf{PCAM}} & \textbf{AVG.} \\
\Xhline{1.1pt}
\multirow{3}{*}{CLIP}  & Clean Acc. & 85.12 & 57.14 & 96.40 & 59.69 & 85.66 & 81.72 & 87.44 & 65.46 & 20.10 & 52.02 & 58.50 & 15.25 & 83.88 & 42.59 & 40.64 & 52.02 & 61.51 \\
 & PGD Rob. & 0.43 & 0.05 & 0.16 & 0.00 & 0.59 & 0.12 & 0.00 & 0.00 & 0.00 & 0.00 & 0.00 & 0.00 & 0.00 & 0.00 & 0.11 & 0.00 & 0.09 \\
 & CW Rob. & 0.00 & 0.00 & 0.03 & 0.00 & 0.07 & 0.08 & 0.00 & 0.00 & 0.00 & 0.00 & 0.00 & 0.00 & 0.00 & 0.00 & 0.11 & 0.94 & 0.08 \\
\Xhline{1.1pt}
\multirow{3}{*}{TTC}
 & Clean Acc. & 81.18 & 56.34 & 95.83 & 34.00 & 86.15 & 76.59 & 64.70 & 63.24 & 15.99 & 41.52 & 46.68 & 11.99 & 80.00 & 53.24 & 35.69 & 52.73 & 55.99 \\
 & PGD Rob. & 28.51 & 9.06 & 52.40 & 12.68 & 36.66 & 27.25 & 24.64 & 13.60 & 6.40 & 12.84 & 13.43 & 2.44 & 17.89 & 13.57 & 11.40 & 47.39 & 20.63 \\
 & CW Rob. & 30.15 & 8.64 & 53.08 & 11.98 & 34.83 & 25.15 & 24.45 & 12.85 & 6.66 & 11.38 & 12.74 & 2.21 & 16.46 & 14.66 & 12.39 & 52.07 & 20.61 \\
\hdashline
\multirow{3}{*}{\color{red}+ \ourmethod}
 & Clean Acc. & 81.15 & 56.26 & 95.85 & 52.54 & 86.46 & 82.80 & 84.38 & 62.42 & 18.21 & 53.77 & 56.49 & 13.40 & 82.90 & 50.56 & 38.14 & 52.77 & 60.51 \\
 & PGD Rob. & \textbf{68.81} & \textbf{38.88} & \textbf{93.09} & \textbf{53.85} & \textbf{82.42} & \textbf{81.76} & \textbf{80.84} & \textbf{56.90} & \textbf{18.39} & \textbf{57.62} & \textbf{56.06} & \textbf{12.09} & \textbf{81.39} & \textbf{19.40} & \textbf{36.65} & \textbf{61.97} & \textbf{56.26} \\
 & CW Rob. & \textbf{68.03} & \textbf{38.16} & \textbf{93.56} & \textbf{54.28} & \textbf{82.94} & \textbf{82.08} & \textbf{81.41} & \textbf{57.42} & \textbf{19.89} & \textbf{59.46} & \textbf{57.43} & \textbf{12.37} & \textbf{81.73} & \textbf{19.66} & \textbf{36.60} & \textbf{61.99} & \textbf{56.69} \\
\Xhline{1.1pt}
\end{tabular}}
\label{tab:attack-strength}
\vspace{-0.70em}
\end{table*}
\begin{table*}[!t]
\caption{\textbf{Attack Methods:} Classification results (\%) under 10-step CW attacks and AutoAttack (\(\epsilon_{\mathrm{adv}}=1/255\)) across sixteen datasets.}
\vspace{-0.9em}
\centering
\resizebox{\textwidth}{!}{%
\setlength{\tabcolsep}{5.0pt}
\renewcommand{\arraystretch}{0.95}
\renewcommand{\cellcolor}[2][]{}
\begin{tabular}{c|c|c|cccccccccccccccc|c}
\Xhline{1.1pt}
\rowcolor{gray!10}
\textbf{Attack} & \textbf{Method} & \textbf{Metric} & \rotatebox{68}{\footnotesize \textbf{CIFAR10}} & \rotatebox{68}{\footnotesize \textbf{CIFAR100}} & \rotatebox{68}{\footnotesize \textbf{STL10}} & \rotatebox{68}{\footnotesize \textbf{ImageNet}} & \rotatebox{68}{\footnotesize \textbf{Caltech101}} & \rotatebox{68}{\footnotesize \textbf{Caltech256}} & \rotatebox{68}{\footnotesize \textbf{OxfordPets}} & \rotatebox{68}{\footnotesize \textbf{Flowers102}} & \rotatebox{68}{\footnotesize \textbf{Aircraft}} & \rotatebox{68}{\footnotesize \textbf{Cars}} & \rotatebox{68}{\footnotesize \textbf{SUN397}} & \rotatebox{68}{\footnotesize \textbf{Country211}} & \rotatebox{68}{\footnotesize \textbf{Food101}} & \rotatebox{68}{\footnotesize \textbf{EuroSAT}} & \rotatebox{68}{\footnotesize \textbf{DTD}} & \rotatebox{68}{\footnotesize \textbf{PCAM}} & \textbf{AVG.} \\
\Xhline{1.1pt}
\multirow{4}{*}{CW} & \multirow{2}{*}{TTC} & Rob. & 29.04 & 14.38 & 76.40 & 36.01 & 66.17 & 58.79 & 57.15 & 36.84 & 12.41 & 30.38 & 39.44 & 6.17 & 54.65 & 12.69 & 27.39 & 52.86 & 38.17 \\
 & & Acc. & 81.18 & 56.34 & 95.85 & 49.39 & 86.53 & 79.66 & 83.35 & 64.16 & 18.00 & 48.16 & 55.13 & 13.08 & 82.18 & 53.24 & 36.98 & 52.73 & 59.75 \\
\cdashline{2-20}
 & \multirow{2}{*}{\color{red}+ \ourmethod} & Rob. & \textbf{42.02} & \textbf{24.35} & \textbf{86.80} & \textbf{54.73} & \textbf{79.35} & \textbf{78.71} & \textbf{81.77} & \textbf{60.56} & \textbf{22.26} & \textbf{62.96} & \textbf{58.66} & \textbf{13.53} & \textbf{82.32} & \textbf{17.77} & \textbf{38.51} & \textbf{77.22} & \textbf{55.10} \\
 & & Acc. & 81.21 & 56.06 & 95.79 & 55.69 & 86.40 & 82.61 & 84.79 & 64.11 & 18.36 & 55.07 & 56.16 & 14.52 & 83.05 & 50.43 & 37.13 & 53.11 & 60.91 \\
\Xhline{1.1pt}
\multirow{4}{*}{AutoAttack} & \multirow{2}{*}{TTC} & Rob. & 53.19 & 29.42 & 86.31 & 41.90 & 75.76 & 71.38 & 57.78 & 40.02 & 15.48 & 26.84 & 47.97 & 8.64 & 59.50 & 28.30 & 31.38 & 56.92 & 45.67 \\
 & & Acc. & 53.21 & 31.83 & 75.79 & 41.60 & 71.57 & 64.71 & 80.38 & 55.54 & 12.75 & 28.81 & 44.69 & 8.12 & 55.62 & 38.50 & 29.41 & 46.85  & 46.21 \\
\cdashline{2-20}
 & \multirow{2}{*}{\color{red}+ \ourmethod} & Rob. & \textbf{73.22} & \textbf{42.71} & \textbf{94.88} & \textbf{53.99} & \textbf{82.49} & \textbf{80.74} & \textbf{77.62} & \textbf{54.51} & \textbf{19.35} & \textbf{39.76} & \textbf{58.50} & \textbf{12.66} & \textbf{79.01} & \textbf{29.11} & \textbf{37.55} & \textbf{57.89} & \textbf{55.87} \\
 & & Acc. & 71.49 & 39.22 & 92.15 & 50.25 & 82.36 & 77.48 & 83.76 & 56.29 & 15.33 & 38.18 & 53.54 & 10.87 & 71.30 & 34.82 & 34.20 & 54.39 & 54.10 \\
\Xhline{1.1pt}
\end{tabular}}
\label{tab:diverse_attack}
\vspace{-1.5em}
\end{table*}
\vspace{-0.5em}
\subsection{Main Results}
\vspace{-0.2em}
\noindent\textbf{Results on Fine-Grained Datasets.}
As shown in Table~\ref{tab:fine_grained_datasets}, \ourmethod improves the adversarial accuracy of TTC, DOC, and MAC across all sixteen datasets, showcasing its effectiveness across counterattack frameworks and recognition domains. The absolute average gains reach 16.92\%, 15.34\%, and 10.29\%, respectively, proving the benefits of explicit semantic guidance. DOC with \ourmethod achieves the highest average adversarial accuracy of 59.61\%, surpassing SCC, the strongest baseline on average, at 51.68\%. Notably, a framework equipped with \ourmethod achieves the best adversarial accuracy on every dataset: DOC leads on ImageNet, OxfordPets, and Food101, MAC excels on CIFAR10 and CIFAR100, while TTC performs best on Cars and PCAM. These results show that \ourmethod complements the strengths of different counterattack frameworks. The robustness gains preserve average clean accuracy: TTC and DOC improve slightly, while MAC remains comparable to its original performance. Together, these findings establish \ourmethod as an effective plug-and-play objective for strengthening test-time counterattacks while maintaining competitive clean performance.

\noindent\textbf{Results on ImageNet-OOD Datasets.}
As shown in Table~\ref{tab:imagenet-ood}, \ourmethod boosts both adversarial and clean accuracy across all four ImageNet-OOD datasets for TTC, DOC, and MAC, demonstrating its effectiveness under distribution shifts. The absolute average adversarial accuracy gains reach 14.61\%, 16.23\%, and 3.99\%, respectively. Notably, DOC with \ourmethod leads on every dataset, achieving an average adversarial accuracy of 52.69\%, substantially exceeding SCC at 38.85\%. TTC with \ourmethod also outperforms SCC on all four datasets, highlighting the benefits of semantic guidance across counterattack frameworks. These robustness gains accompany improved clean accuracy on every dataset for all three frameworks. MAC with \ourmethod achieves the highest average clean accuracy among the evaluated defenses, demonstrating a favorable robustness--accuracy trade-off. Together, these results strongly support the effectiveness of \ourmethod in enhancing test-time counterattacks under distribution shifts while improving clean recognition performance.

\noindent\textbf{Robustness under Varying Attack Strengths.}
Table~\ref{tab:attack-strength} shows that \ourmethod substantially strengthens TTC under both PGD and CW attacks ($\epsilon_{\mathrm{adv}}=4/255$) across all sixteen datasets. CLIP and vanilla TTC achieve limited adversarial robustness, whereas incorporating \ourmethod raises the average robust accuracy to over 56\% for both attacks. The improvements are consistent across datasets. Meanwhile, \ourmethod improves TTC's average clean accuracy to 60.51\%, approaching that of clean CLIP. These results demonstrate that \ourmethod provides robust cross-attack improvements while preserving the clean-data performance of the underlying counterattack. Complete results for DOC, MAC, and their corresponding +\ourmethod variants are provided in \textbf{Appendix}~\ref{apxsec:Attack_Strength_Results}.

\noindent\textbf{Robustness under Diverse Attack Methods.}
The results in Table~\ref{tab:diverse_attack} demonstrate that \ourmethod substantially strengthens TTC against both CW attacks and AutoAttack. Under CW attacks, incorporating \ourmethod consistently improves robustness across datasets, with particularly strong gains on fine-grained recognition benchmarks. The improvements extend to AutoAttack, validating the effectiveness of semantic guidance under diverse attack mechanisms rather than a single attack setting. These results highlight the complementary roles of semantic-anchor attraction and class-conditioned textual repulsion in guiding counterattacked representations toward reliable semantic regions beyond feature displacement alone. The gains are accompanied by competitive clean accuracy, supporting \ourmethod as an effective plug-and-play module.

\begin{figure*}[!t]
    \centering
    \begin{minipage}[t]{0.32\linewidth}
        \centering
        \includegraphics[width=\linewidth]{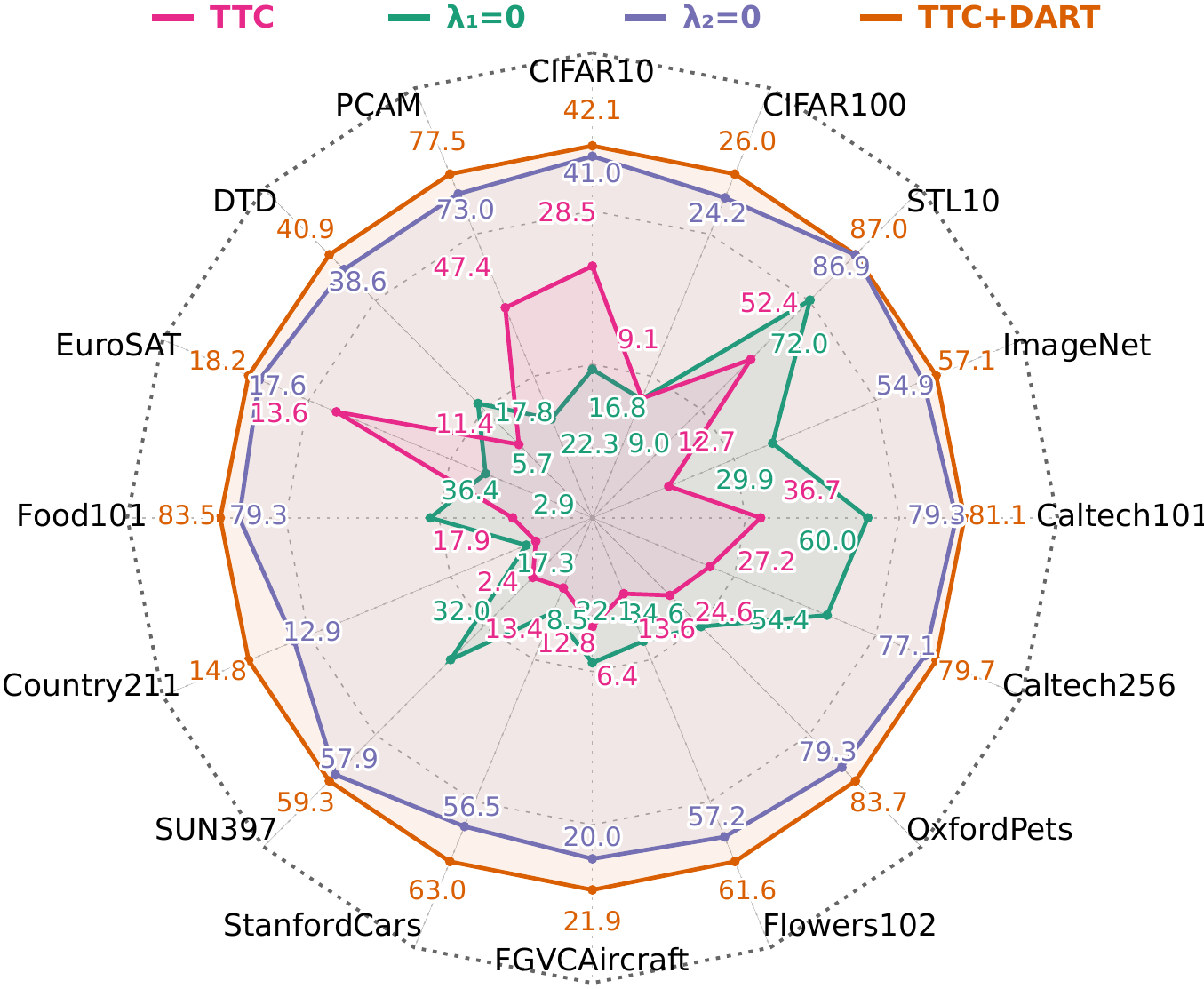}
    \end{minipage}\hfill
    \begin{minipage}[t]{0.32\linewidth}
        \centering
        \includegraphics[width=\linewidth]{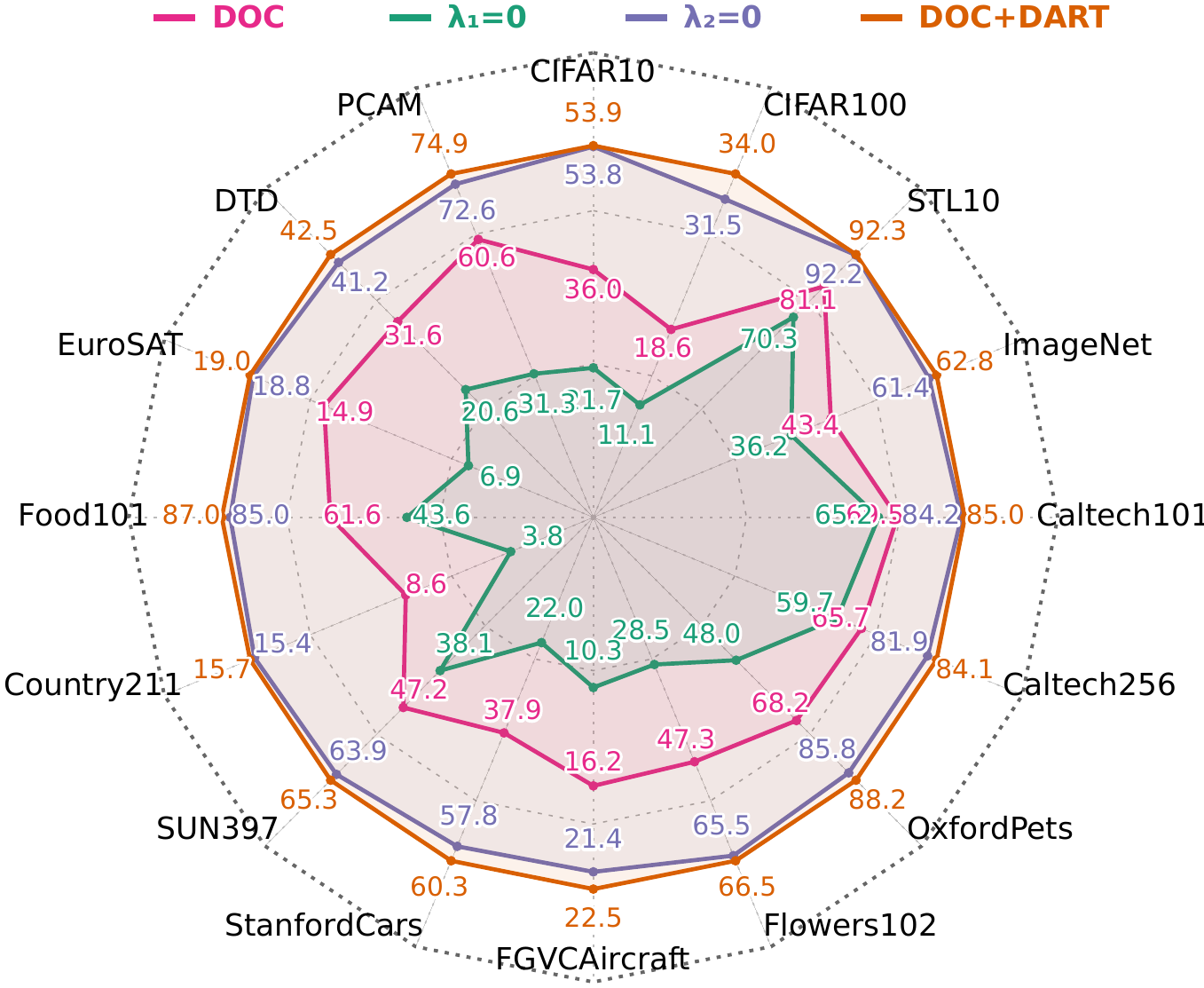}
    \end{minipage}\hfill
    \begin{minipage}[t]{0.32\linewidth}
        \centering
        \includegraphics[width=\linewidth]{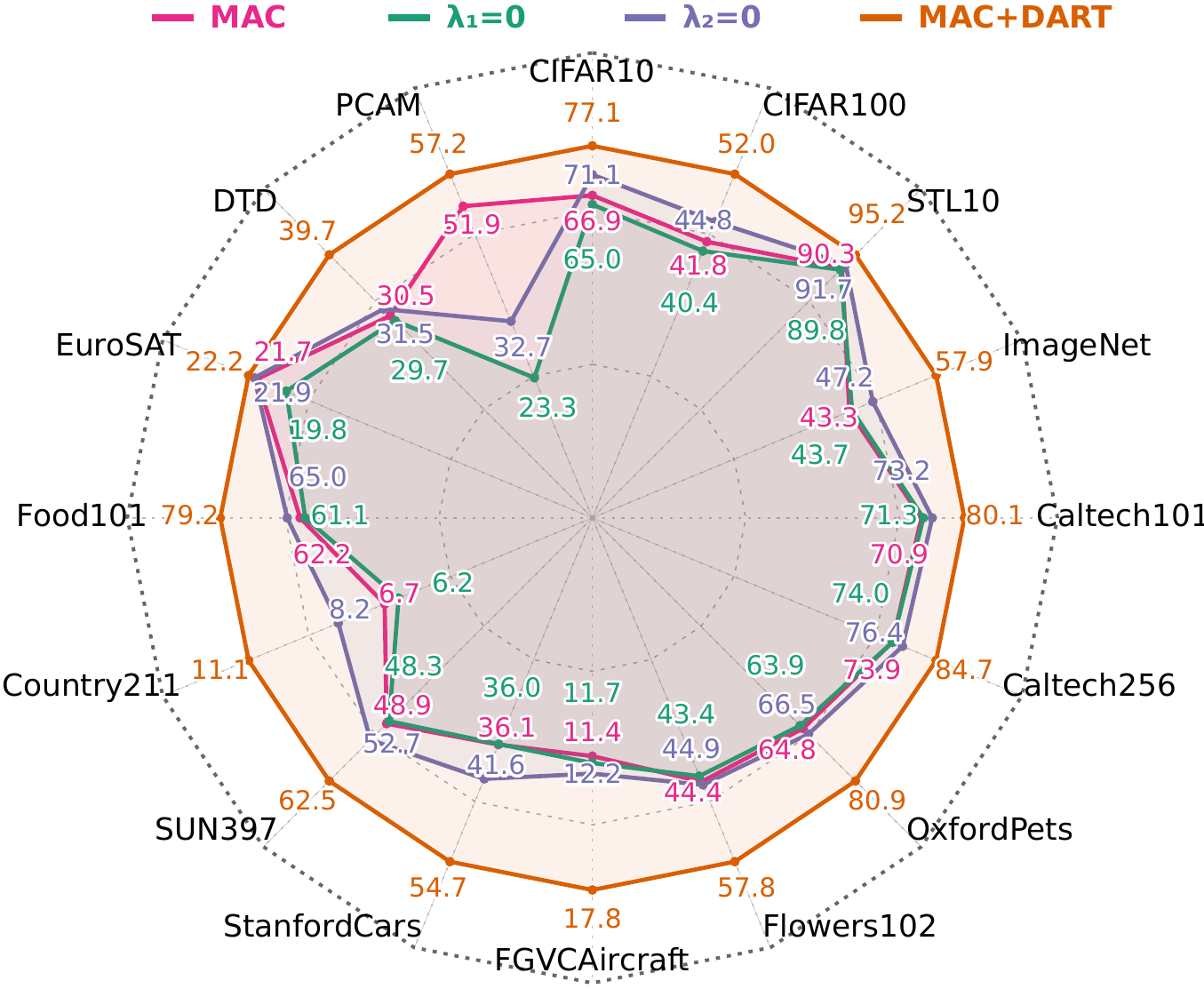}
    \end{minipage}
    \vspace{-0.5em}
    \caption{\textbf{Attraction \& Repulsion:} Robust accuracy under PGD-10 with $\epsilon_{\mathrm{adv}}=1/255$ with and without the attraction and repulsion terms.}
    \label{fig:dart_ablation_radars}
    \vspace{-1.0em}
\end{figure*}

\vspace{-0.2em}
\subsection{Ablation \& Sensitivity Study}
\vspace{-0.2em}
\noindent\textbf{Ablation of Attraction \& Repulsion.}
Figure~\ref{fig:dart_ablation_radars} shows that the full \ourmethod objective achieves strong and consistent robust accuracy across datasets for TTC, DOC, and MAC. Removing the attraction term ($\lambda_1=0$) substantially degrades robustness on most datasets, highlighting its key role in recovering adversarially perturbed inputs. Removing the repulsion term ($\lambda_2=0$) also reduces performance on many datasets, showing that it provides complementary gains. Together, these results demonstrate the effectiveness of combining attraction and repulsion in the proposed \ourmethod. Detailed per-dataset results are provided in \textbf{Appendix}~\ref{apxsec:Attraction_Repulsion}.

\begin{figure}[!t]
    \centering
    \includegraphics[width=\linewidth]{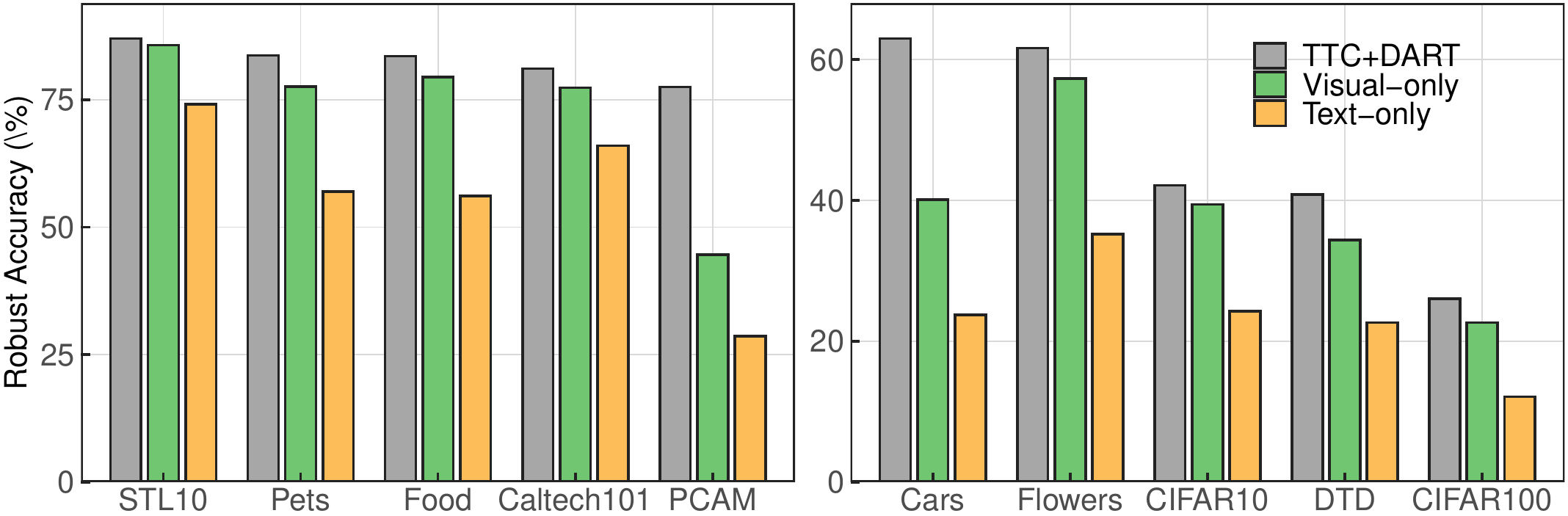}
    \vspace{-1.7em}
    \caption{\textbf{Visual \& Textual Anchors:} Under 10-step PGD attack (\(\epsilon_{\mathrm{adv}}=1/255\)), our TCC + \ourmethod performs best, highlighting the complementarity of visual consistency and fine-grained semantics.}
    \label{fig:anchor_comparison_bar}
    \vspace{-1.5em}
\end{figure}
\noindent\textbf{Ablation of Visual \& Textual Anchors.}
Figure~\ref{fig:anchor_comparison_bar} compares the robust accuracy of visual-only, textual-only, and combined visual-textual anchors across the evaluated datasets. The combined anchor consistently achieves the strongest performance, while the visual-only configuration generally ranks second and the textual-only configuration performs lowest. This trend is especially clear on fine-grained and high-difficulty datasets, where visual consistency provides a strong instance-level recovery signal and textual semantics further improve the recovery direction. The consistently superior performance of the combined anchor demonstrates that the two sources of guidance are complementary and that their integration is essential for reliable semantic recovery.

\begin{figure}[t]
    \centering
    \begin{minipage}[t]{0.345\linewidth}
        \centering
        \includegraphics[width=\linewidth]{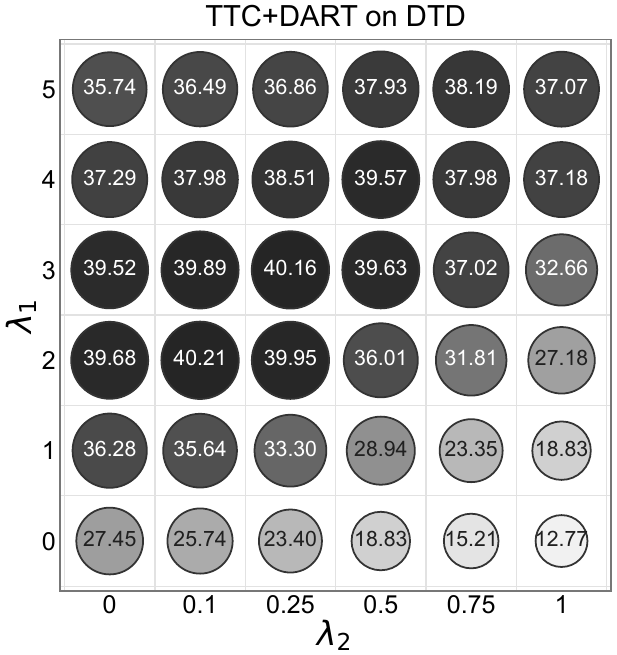}
    \end{minipage}\hfill
    \begin{minipage}[t]{0.322\linewidth}
        \centering
        \includegraphics[width=\linewidth]{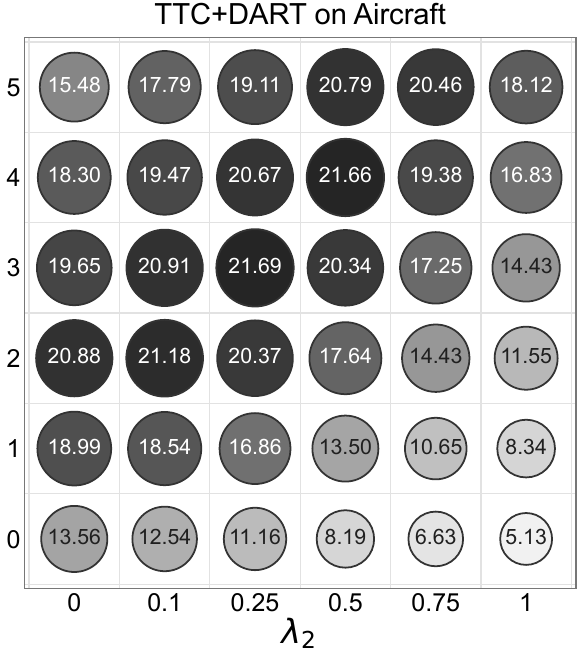}
    \end{minipage}\hfill
    \begin{minipage}[t]{0.322\linewidth}
        \centering
        \includegraphics[width=\linewidth]{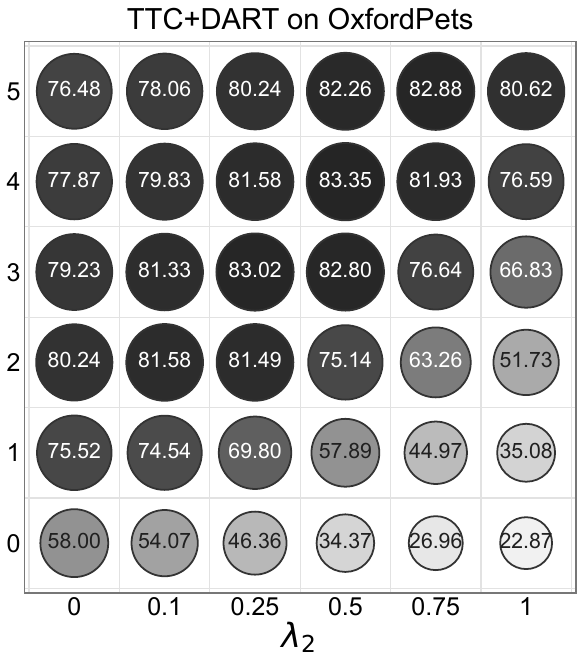}
    \end{minipage}
    \vspace{-0.9em}
    \caption{\textbf{Sensitivity to $\lambda_1\&\lambda_2$:} Numbers show robust accuracy.}
    \label{fig:lambda_sensitivity}
    \vspace{-1em}
\end{figure}

\noindent\textbf{Sensitivity of Parameters $\lambda_1\&\lambda_2$.}
Figure~\ref{fig:lambda_sensitivity} examines the joint effects of attraction and repulsion for TTC+\ourmethod on DTD, Aircraft, and OxfordPets. Increasing $\lambda_2$ without attraction consistently degrades robustness, whereas combining sufficient attraction with moderate repulsion improves performance across all three datasets. Although the optimal balance varies by dataset, $\lambda_1=3$ and $\lambda_2=0.5$ consistently achieve competitive robust accuracy, supporting their use as an effective shared configuration.

\begin{figure}[t]
    \centering
    \includegraphics[width=\linewidth]{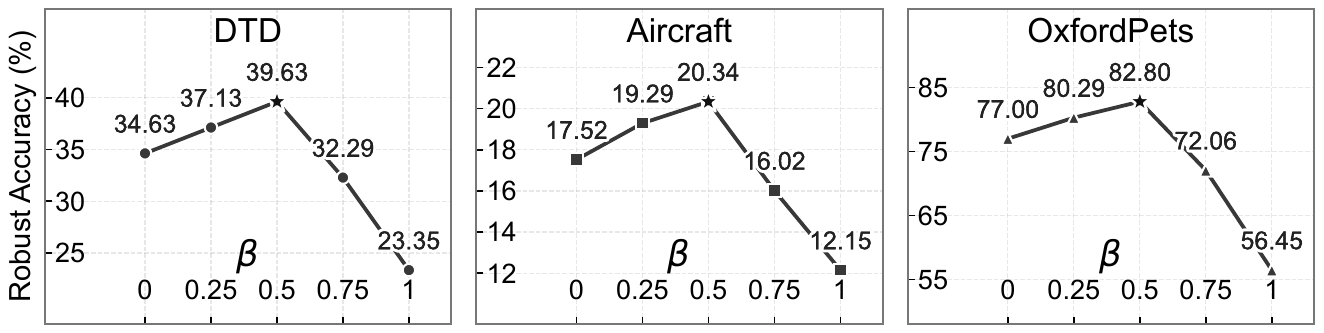}
    \vspace{-1.2em}
    \caption{\textbf{Sensitivity to $\beta$:} Numbers indicate robust accuracy (\%).}
    \label{fig:beta_sensitivity}
    \vspace{-1.2em}
\end{figure}

\noindent\textbf{Sensitivity of Anchor Contribution Coefficient $\beta$.}
Figure~\ref{fig:beta_sensitivity} examines the contribution of visual and textual anchors by varying $\beta$ on DTD, Aircraft, and OxfordPets. Across all three datasets, robust accuracy improves as $\beta$ increases from $0$ to $0.5$, then declines with further increases. The consistent peak at $\beta=0.5$ demonstrates the complementary benefits of transformation-consistent visual features and fine-grained textual semantics, supporting equal weighting as an effective shared configuration for constructing the semantic anchor.

%% file: sec/5-conclu.tex
\vspace{-0.4em}
\section{Conclusion}
\label{sec:conclusion}
\vspace{-0.4em}
This work develops direction-aware test-time counterattacks to improve CLIP's zero-shot adversarial robustness. We propose \ourmethod, which guides recovery through complementary attraction and repulsion rather than merely escaping adversarial regions. A stable semantic anchor combines transformation-consistent visual and fine-grained textual features for attraction, while class-conditioned textual uniformity provides weighted repulsion. Together, these components guide corrective input perturbations toward semantic recovery without updating pretrained parameters. Experiments show that \ourmethod consistently improves multiple test-time counterattack methods while maintaining competitive clean accuracy, supporting its use as a plug-and-play objective and the value of directional guidance for CLIP defense.

%% file: sec/X_suppl.tex
\clearpage
\setcounter{page}{1}
\makeatletter
\renewcommand{\maketitlesupplementary}{%
  \clearpage
  \onecolumn
  \begin{center}
    \Large
    \textbf{\thetitle}\\
    \vspace{0.5em}Supplementary Material\\
    \vspace{1.0em}
  \end{center}
}
\makeatother
\maketitlesupplementary

\makeatletter
\newcommand{\appendixcontents}{\section*{Contents}\@starttoc{apxtoc}}
\renewcommand{\l@section}{\@dottedtocline{1}{0em}{3.2em}}
\renewcommand{\@dotsep}{1.5}
\makeatother
\newcommand{\appendixsection}[1]{\vspace{-0.4em}\section{#1}\vspace{-0.4em}\addcontentsline{apxtoc}{section}{\protect\numberline{\thesection}#1}}
\newcommand{\appendixsubsection}[1]{\vspace{-0.2em}\subsection{#1}\vspace{-0.2em}\addcontentsline{apxtoc}{subsection}{\protect\numberline{\thesubsection}#1}}
\renewcommand{\thesection}{S.\arabic{section}}
\renewcommand{\theHsection}{supplementary.\arabic{section}}
\renewcommand{\theHsubsection}{supplementary.\arabic{section}.\arabic{subsection}}
\setcounter{tocdepth}{2}
\appendixcontents

\setcounter{section}{0}
\appendixsection{Data Statistic}
\label{apxsec:Data_Statistic}
\begin{table*}[h]
\centering
\caption{Statistics of the twenty evaluation datasets used in this paper.}
\label{tab:data-statistics}
\vspace{-0.8em}
\resizebox{\textwidth}{!}{%
\setlength{\tabcolsep}{5.0pt}
\renewcommand{\arraystretch}{1.00}
\begin{tabular}{l|c|c|c|r|r}
\Xhline{1.1pt}
\multicolumn{1}{c|}{\textbf{Dataset}} & \multicolumn{1}{c|}{\textbf{Description}} & \multicolumn{1}{c|}{\textbf{Evaluation Split}} & \multicolumn{1}{c|}{\textbf{\# Classes}} & \multicolumn{1}{c|}{\textbf{\# Eval.}} & \multicolumn{1}{c}{\textbf{Hand-crafted Prompt}} \\
\Xhline{1.1pt}
CIFAR10 & Object images & Test set & 10 & 10,000 & A photo of a [CLASS]. \\
CIFAR100 & Object images & Test set & 100 & 10,000 & A photo of a [CLASS]. \\
STL10 & Object images & Test set & 10 & 8,000 & A photo of a [CLASS]. \\
ImageNet & Object and scene images & Validation set & 1,000 & 50,000 & A photo of a [CLASS]. \\
Caltech101 & Object images & Full dataset & 101 & 8,677 & A photo of [CLASS]. \\
Caltech256 & Object images & Full dataset & 256 & 29,780 & A photo of a [CLASS]. \\
OxfordPets & Pet images & Test set & 37 & 3,669 & A photo of a [CLASS]. \\
Flowers102 & Flower images & Test set & 102 & 6,149 & A photo of a [CLASS]. \\
FGVCAircraft & Aircraft images & Test set & 100 & 3,333 & A photo of a [CLASS]. \\
StanfordCars & Car images & Test set & 196 & 8,041 & A photo of a [CLASS]. \\
SUN397 & Scene images & Full dataset & 397 & 108,754 & A photo of a [CLASS] scene. \\
Country211 & Geolocation images & Test set & 211 & 21,100 & A photo of a [CLASS]. \\
Food101 & Food images & Test set & 101 & 25,250 & A photo of a [CLASS]. \\
EuroSAT & Sentinel-2 satellite images & Full dataset & 10 & 27,000 & A photo of [CLASS]. \\
DTD & Texture images & Test set & 47 & 1,880 & A surface with a [CLASS] texture. \\
PCAM & Lymph node histopathology images & Test set & 2 & 32,768 & A photo of a [CLASS]. \\
\hline
ImageNet-A & Adversarially filtered images & Test set & 200 & 7,500 & This is a photo of a [CLASS]. \\
ImageNet-V2 & New ImageNet test images & Test set & 1,000 & 10,000 & This is a photo of a [CLASS]. \\
ImageNet-R & Rendition images & Test set & 200 & 30,000 & This is a photo of a [CLASS]. \\
ImageNet-Sketch & Sketch images & Test set & 1,000 & 50,889 & This is a photo of a [CLASS]. \\
\Xhline{1.1pt}
\end{tabular}%
}
\vspace{-1.0em}
\end{table*}

\appendixsubsection{Details of Fine-Grained Datasets}
\label{apxsubsec:Details_Fine-Grained}

We evaluate on sixteen datasets spanning general object recognition, fine-grained recognition, scene classification, geolocation, remote sensing, texture recognition, and histopathology. This collection covers diverse visual domains and levels of semantic granularity. Table~\ref{tab:data-statistics} summarizes their evaluation settings and prompt templates. Below, we briefly describe the visual characteristics of each dataset.

\begin{itemize}
\item \textbf{CIFAR10}~\cite{krizhevsky2012imagenet} features small color images of common objects, including animals and vehicles. Its varied object categories provide a compact benchmark for generic visual recognition.

\item \textbf{CIFAR100}~\cite{krizhevsky2012imagenet} contains small color images spanning a broad range of object categories, from animals and plants to vehicles and household items. The fine-grained label space makes recognition more challenging than in CIFAR10.

\item \textbf{STL10}~\cite{coates2011analysis} depicts animals and vehicles in higher-resolution color images than CIFAR10. Its natural image variation makes it a useful benchmark for object recognition under diverse appearances.

\item \textbf{ImageNet}~\cite{deng2009imagenet} is a large-scale object recognition dataset with a broad semantic category hierarchy. Its images capture substantial variation in object appearance, pose, and background.

\item \textbf{Caltech101}~\cite{fei2006one} features object-centered images spanning animals, vehicles, and everyday objects, with variation in pose, scale, and background.

\item \textbf{Caltech256}~\cite{griffin2008learning} offers broad object-category coverage, including animals, artifacts, and everyday objects in diverse contexts.

\item \textbf{OxfordPets}~\cite{parkhi2012cats} features cat and dog breeds with substantial variation in pose, scale, and lighting. Visually similar breeds require fine-grained discrimination.

\item \textbf{Flowers102}~\cite{nilsback2008automated} features flowers with considerable variation in scale, pose, and illumination. Many species have similar appearances, requiring fine-grained discrimination.

\item \textbf{FGVCAircraft}~\cite{maji2013fine} provides hierarchical aircraft labels at the variant, family, and manufacturer levels. Recognition relies on subtle structural details despite changes in viewpoint and livery.

\item \textbf{StanfordCars}~\cite{krause20133d} distinguishes car models through fine-grained visual cues such as body shape and trim details, across varied viewpoints, settings, and illumination.

\item \textbf{SUN397}~\cite{xiao2010sun} covers indoor and outdoor scenes, with recognition driven by global layout and contextual cues rather than a single foreground object.

\item \textbf{Country211}~\cite{radford2021learning} supports geographic recognition from geotagged photographs, using visual context such as architecture and landscapes.

\item \textbf{Food101}~\cite{bossard2014food} features diverse dishes with overlapping ingredients and presentation styles. Recognition depends on subtle differences in color, texture, and composition.

\item \textbf{EuroSAT}~\cite{helber2019eurosat} uses satellite imagery to represent land use and land cover, including agriculture, forests, built-up areas, and water. Its overhead viewpoint contrasts with ground-level photographs.

\item \textbf{DTD (Describable Textures Dataset)}~\cite{cimpoi2014describing} focuses on human-perceived surface properties such as pattern, regularity, and material appearance. Recognition depends on local texture cues rather than object identity.

\item \textbf{PatchCamelyon (PCAM)}~\cite{ehteshami2017diagnostic} is a histopathology benchmark for identifying metastatic tissue in lymph-node image patches. Its microscopic tissue patterns differ markedly from natural-image content.
\end{itemize}

\appendixsubsection{Details of OOD Datasets}
\label{apxsubsec:Details_OOD}

To assess robustness under distribution shifts, we evaluate on four ImageNet variants that differ from the standard validation images in their source, visual style, or difficulty.

\begin{itemize}
\item \textbf{ImageNet-V2}~\cite{recht2019imagenet} is a newly collected test set designed to match the original ImageNet data collection process. It provides an independent sample for assessing generalization beyond the original benchmark collection.

\item \textbf{ImageNet-Sketch}~\cite{wang2019learning} presents ImageNet object categories as hand-drawn sketches. Its sparse contours and lack of photographic texture make it a pronounced visual-domain shift.

\item \textbf{ImageNet-A}~\cite{hendrycks2021natural} contains naturally occurring examples that are difficult for standard classifiers to recognize. The images retain natural visual content while emphasizing challenging object appearances and contexts.

\item \textbf{ImageNet-R}~\cite{hendrycks2021many} contains renditions of ImageNet object classes, including artistic and non-photographic depictions. Recognition requires transferring object semantics across substantial changes in visual style.
\end{itemize}

\appendixsection{More Implementation Details}
\label{apxsec:Implementation}
We follow the settings in the original TTC, MAC, and DOC papers, with targeted tuning of selected hyperparameters.

\noindent\textbf{TTC.}~\cite{xing2025clip} We use a counterattack budget of 4/255, two iterations, and a step size of 1/255. The threshold is 0.2, and the weighting coefficient is 2.

\noindent\textbf{MAC.}~\cite{kim2026when} We use a budget of 8/255, four iterations, and a step size of 2/255. The threshold is 0.5, the temperature specified by \texttt{tau\_temp} is 0.01, and the number of views is eight.

\noindent\textbf{DOC.}~\cite{jiang2026doc} We use a budget of 4/255, three iterations, and a step size of 1/255, with a weighting coefficient of 2. The effective threshold is 0.19. The sigmoid gate temperature is 70.

\appendixsection{Running Time Analysis}
\label{apxsec:Running}

Table~\ref{tab:running-time} shows a stable anchor-computation cost across datasets, averaging 49.694$\pm$0.461 ms/image. Beyond this shared component, adding \ourmethod increases the measured TTC, DOC, and MAC runtimes by only about 1--1.5\%. This separation highlights the small framework-specific overhead and the predictable cost of anchor computation across datasets.

\begin{table*}[!h]
\caption{Mean and standard deviation of inference times across twenty datasets, in ms/image. Anchor construction is reported separately from method timings.}
\vspace{-0.8em}
\centering
\resizebox{\textwidth}{!}{%
\setlength{\tabcolsep}{4pt}
\renewcommand{\arraystretch}{1.05}
\begin{tabular}{c|c|cccccc}
\Xhline{1.1pt}
\textbf{Statistic} & \textbf{Anchor calculation} & \textbf{TTC} & \textbf{TTC \color{red}+ \ourmethod} & \textbf{DOC} & \textbf{DOC \color{red}+ \ourmethod} & \textbf{MAC} & \textbf{MAC \color{red}+ \ourmethod} \\
\hline
Mean$\pm$Std. (ms/image) & 49.694$\pm$0.461 & 3.710$\pm$0.023 & 3.765$\pm$0.053 & 4.130$\pm$0.043 & 4.174$\pm$0.069 & 44.660$\pm$0.593 & 45.226$\pm$1.098 \\
\Xhline{1.1pt}
\end{tabular}}
\label{tab:running-time}
\vspace{-1.0em}
\end{table*}

\appendixsection{Visualization of \ourmethod's Counterattacks}
\label{apxsec:Visualization}

\begin{figure*}[!t]
    \centering
    \includegraphics[width=\linewidth]{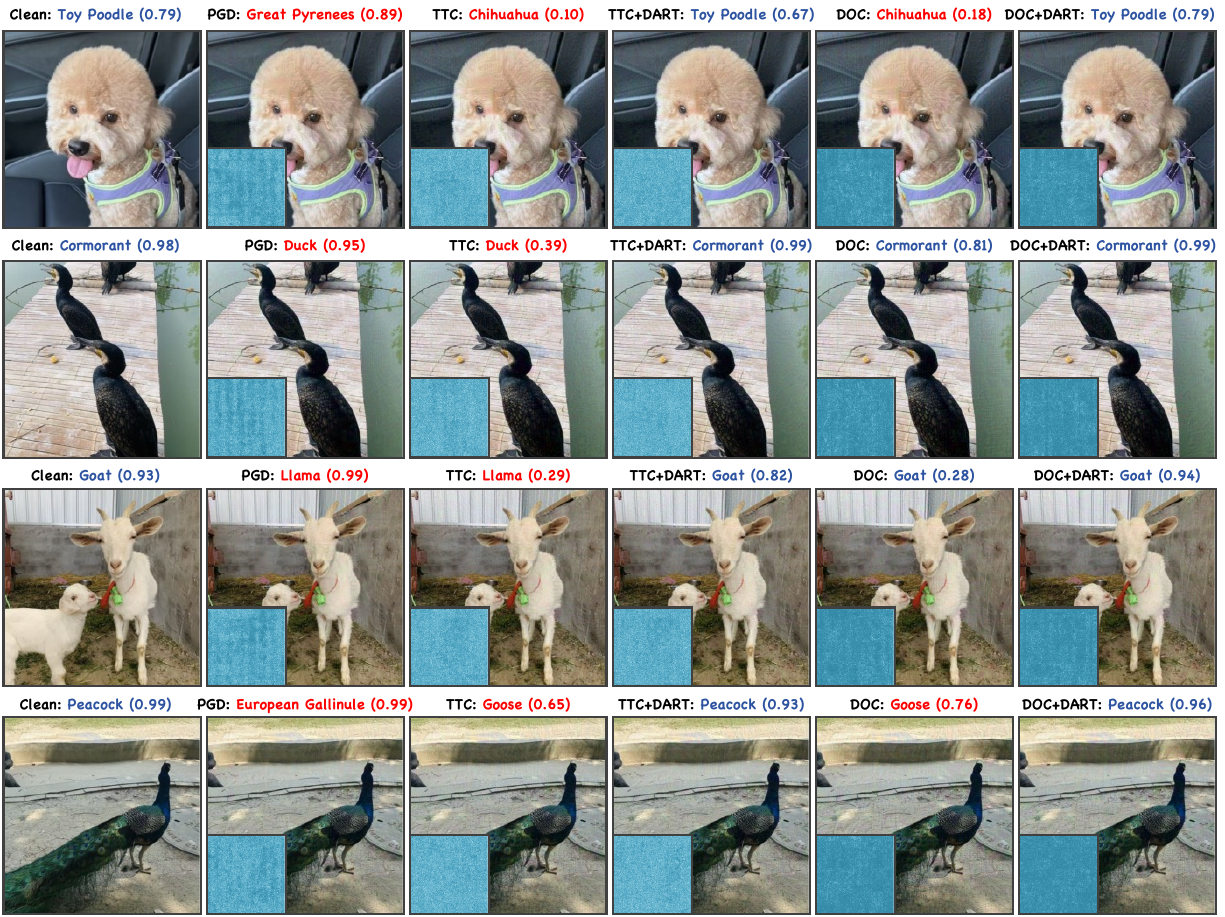}
    \vspace{-1.9em}
    \caption{Qualitative counterattack examples on four images. Columns show predictions for the clean inputs, PGD, TTC, TTC+\ourmethod, DOC, and DOC+\ourmethod (left to right). Labels give the predicted class and confidence; insets show the corresponding noise or counter-noise.}
    \label{fig:case_study}
    \vspace{-1.5em}
\end{figure*}

Figure~\ref{fig:case_study} illustrates how both TTC+\ourmethod and DOC+\ourmethod correct prediction errors and strengthen confidence in correct predictions. For the dog image, PGD predicts Great Pyrenees, while TTC and DOC predict Chihuahua; both \ourmethod variants recover Toy Poodle. For the peacock image, PGD predicts European Gallinule and TTC and DOC predict Goose, while both variants correctly identify Peacock. On the cormorant and goat images, DOC already predicts the clean-image class, but with lower confidence than the two \ourmethod variants. For Cormorant, DOC has confidence 0.81, compared with 0.99 for both variants; for Goat, its confidence is 0.28, compared with 0.82 for TTC+\ourmethod and 0.94 for DOC+\ourmethod. These examples show that both variants correct errors made by the baselines and strengthen already-correct predictions.

\appendixsection{Complete Results about Robustness under Varying Attack Strengths}
\label{apxsec:Attack_Strength_Results}

The results in Table~\ref{tab:attack-strength-complete} demonstrate that \ourmethod remains highly effective under a substantially stronger attack budget of $\epsilon_{\mathrm{adv}}=4/255$, four times the standard $1/255$ setting. Even under this more demanding perturbation, \ourmethod improves robust accuracy on every dataset for all three counterattack frameworks under both PGD and CW, with average gains of approximately 8-36\%. DOC+\ourmethod achieves the strongest average under PGD, while TTC+\ourmethod leads under CW. This cross-attack pattern highlights the broad applicability of the semantic guidance. Average clean accuracy remains around 60\%, underscoring that \ourmethod delivers broad robustness gains at the stronger attack budget while retaining competitive clean performance.

\begin{table*}[!t]
\caption{Complete classification accuracy (\%) on clean images (Clean Acc.) and adversarial images (Rob.) under 10-step PGD and 10-step CW attacks ($\epsilon_{\mathrm{adv}}=4/255$) across sixteen datasets.}
\vspace{-0.8em}
\centering
\resizebox{\textwidth}{!}{%
\setlength{\tabcolsep}{4.0pt}
\renewcommand{\arraystretch}{1.0}
\begin{tabular}{c|r|cccccccccccccccc|c}
\Xhline{1.1pt}
\rowcolor{gray!10}
\textbf{Method} & \multicolumn{1}{c|}{\textbf{Metric}} & \rotatebox{68}{\footnotesize \textbf{CIFAR10}} & \rotatebox{68}{\footnotesize \textbf{CIFAR100}} & \rotatebox{68}{\footnotesize \textbf{STL10}} & \rotatebox{68}{\footnotesize \textbf{ImageNet}} & \rotatebox{68}{\footnotesize \textbf{Caltech101}} & \rotatebox{68}{\footnotesize \textbf{Caltech256}} & \rotatebox{68}{\footnotesize \textbf{OxfordPets}} & \rotatebox{68}{\footnotesize \textbf{Flowers102}} & \rotatebox{68}{\footnotesize \textbf{Aircraft}} & \rotatebox{68}{\footnotesize \textbf{Cars}} & \rotatebox{68}{\footnotesize \textbf{SUN397}} & \rotatebox{68}{\footnotesize \textbf{Country211}} & \rotatebox{68}{\footnotesize \textbf{Food101}} & \rotatebox{68}{\footnotesize \textbf{EuroSAT}} & \rotatebox{68}{\footnotesize \textbf{DTD}} & \rotatebox{68}{\footnotesize \textbf{PCAM}} & \textbf{AVG.} \\
\Xhline{1.1pt}
\multirow{3}{*}{CLIP}  & Clean Acc. & 85.12 & 57.14 & 96.40 & 59.69 & 85.66 & 81.72 & 87.44 & 65.46 & 20.10 & 52.02 & 58.50 & 15.25 & 83.88 & 42.59 & 40.64 & 52.02 & 61.51 \\
 & PGD Rob. & 0.43 & 0.05 & 0.16 & 0.00 & 0.59 & 0.12 & 0.00 & 0.00 & 0.00 & 0.00 & 0.00 & 0.00 & 0.00 & 0.00 & 0.11 & 0.00 & 0.09 \\
 & CW Rob. & 0.00 & 0.00 & 0.03 & 0.00 & 0.07 & 0.08 & 0.00 & 0.00 & 0.00 & 0.00 & 0.00 & 0.00 & 0.00 & 0.00 & 0.11 & 0.94 & 0.08 \\
\Xhline{1.1pt}
\multirow{3}{*}{TTC}
 & Clean Acc. & 81.18 & 56.34 & 95.83 & 34.00 & 86.15 & 76.59 & 64.70 & 63.24 & 15.99 & 41.52 & 46.68 & 11.99 & 80.00 & 53.24 & 35.69 & 52.73 & 55.99 \\
 & PGD Rob. & 28.51 & 9.06 & 52.40 & 12.68 & 36.66 & 27.25 & 24.64 & 13.60 & 6.40 & 12.84 & 13.43 & 2.44 & 17.89 & 13.57 & 11.40 & 47.39 & 20.63 \\
 & CW Rob. & 30.15 & 8.64 & 53.08 & 11.98 & 34.83 & 25.15 & 24.45 & 12.85 & 6.66 & 11.38 & 12.74 & 2.21 & 16.46 & 14.66 & 12.39 & 52.07 & 20.61 \\
\hdashline
\multirow{3}{*}{\color{red}+ \ourmethod}
 & Clean Acc. & 81.15 & 56.26 & 95.85 & 52.54 & 86.46 & 82.80 & 84.38 & 62.42 & 18.21 & 53.77 & 56.49 & 13.40 & 82.90 & 50.56 & 38.14 & 52.77 & 60.51 \\
 & PGD Rob. & 68.81 & 38.88 & 93.09 & 53.85 & 82.42 & 81.76 & 80.84 & 56.90 & 18.39 & 57.62 & 56.06 & 12.09 & 81.39 & 19.40 & 36.65 & 61.97 & 56.26 \\
 & CW Rob. & 68.03 & 38.16 & 93.56 & 54.28 & 82.94 & 82.08 & 81.41 & 57.42 & 19.89 & 59.46 & 57.43 & 12.37 & 81.73 & 19.66 & 36.60 & 61.99 & 56.69 \\
\Xhline{1.1pt}
\multirow{3}{*}{DOC}
 & Clean Acc. & 81.25 & 55.96 & 95.83 & 41.91 & 86.54 & 79.24 & 74.05 & 64.48 & 18.15 & 48.51 & 47.15 & 13.46 & 82.46 & 52.92 & 36.44 & 53.84 & 58.26 \\
 & PGD Rob. & 38.14 & 15.46 & 69.16 & 24.64 & 52.05 & 43.08 & 46.52 & 27.99 & 11.19 & 24.57 & 16.71 & 4.98 & 34.74 & 14.49 & 19.68 & 52.95 & 31.02 \\
 & CW Rob. & 35.68 & 12.10 & 66.42 & 20.91 & 48.07 & 39.16 & 41.89 & 25.11 & 10.11 & 20.20 & 14.08 & 3.66 & 29.26 & 14.41 & 17.13 & 52.73 & 28.18 \\
\hdashline
\multirow{3}{*}{\color{red}+ \ourmethod}
 & Clean Acc. & 81.27 & 56.23 & 95.70 & 54.70 & 86.49 & 83.23 & 85.04 & 64.74 & 19.32 & 55.83 & 58.11 & 14.53 & 83.40 & 53.11 & 37.07 & 52.98 & 61.36 \\
 & PGD Rob. & 70.15 & 41.38 & 94.33 & 60.93 & 84.38 & 83.02 & 87.93 & 66.19 & 22.02 & 65.41 & 62.90 & 15.71 & 87.41 & 20.73 & 41.28 & 74.46 & 61.14 \\
 & CW Rob. & 64.38 & 34.23 & 92.39 & 52.12 & 80.44 & 78.74 & 77.98 & 54.74 & 18.54 & 55.30 & 54.64 & 11.41 & 79.57 & 17.61 & 34.73 & 59.06 & 54.12 \\
\Xhline{1.1pt}
\multirow{3}{*}{MAC}
 & Clean Acc. & 84.09 & 57.25 & 96.28 & 61.70 & 85.81 & 81.49 & 87.35 & 64.95 & 19.71 & 51.65 & 59.39 & 14.45 & 83.23 & 41.85 & 40.00 & 60.17 & 61.84 \\
 & PGD Rob. & 36.02 & 18.77 & 72.78 & 26.52 & 57.36 & 52.27 & 39.68 & 19.89 & 9.84 & 26.30 & 34.50 & 3.73 & 40.34 & 8.31 & 17.98 & 38.39 & 31.42 \\
 & CW Rob. & 36.47 & 16.96 & 71.31 & 24.69 & 49.74 & 49.64 & 37.45 & 16.12 & 7.95 & 24.10 & 32.83 & 3.65 & 37.76 & 7.07 & 15.27 & 38.25 & 29.33 \\
\hdashline
\multirow{3}{*}{\color{red}+ \ourmethod}
 & Clean Acc. & 84.16 & 58.01 & 96.20 & 58.78 & 79.21 & 83.87 & 84.52 & 62.24 & 18.24 & 56.73 & 60.36 & 13.60 & 81.96 & 32.78 & 40.43 & 55.84 & 60.43 \\
 & PGD-10 Rob. & 47.93 & 27.58 & 78.76 & 37.77 & 60.55 & 64.82 & 50.97 & 27.06 & 11.94 & 43.50 & 43.91 & 6.54 & 52.40 & 8.56 & 21.70 & 46.16 & 39.38 \\
 & CW-10 Rob. & 44.95 & 27.71 & 77.21 & 33.90 & 61.60 & 64.09 & 56.17 & 39.42 & 8.49 & 28.64 & 36.54 & 5.41 & 48.10 & 15.50 & 24.84 & 43.31 & 38.49 \\
\Xhline{1.1pt}
\end{tabular}}
\label{tab:attack-strength-complete}
\end{table*}

\appendixsection{Detailed Ablation of Attraction and Repulsion.}
\label{apxsec:Attraction_Repulsion}

We ablate the two direction-aware terms in Equation~\eqref{eq:objective} for TTC, DOC, and MAC under a 10-step PGD attack with $\epsilon_{\mathrm{adv}}=1/255$. The full objective retains both terms, while the $\lambda_1=0$ and $\lambda_2=0$ variants remove the semantic-anchor attraction and textual-repulsion terms, respectively. We report robust (Rob.) and clean (Acc.) accuracy across all sixteen datasets. Consistent with these visual trends in Figure~\ref{fig:dart_ablation_radars}, Table~\ref{tab:ablation-lambdas} shows that the complete direction-aware objective achieves the strongest adversarial performance across all datasets and counterattack frameworks. The full objective maintains comparable clean accuracy across variants, indicating that its robustness gains arise from more effective semantic recovery rather than altered clean predictions. These results strongly validate the complementary design of \ourmethod, as removing either term consistently weakens adversarial performance, and underscore the importance of jointly modeling attraction and repulsion.

\begin{table*}[!t]
\vspace{-0.5em}
\caption{Ablation of the semantic-anchor attraction and textual-repulsion terms in \ourmethod under a 10-step PGD attack with $\epsilon_{\mathrm{adv}}=1/255$. $\lambda_1=0$ removes attraction, and $\lambda_2=0$ removes repulsion.}
\vspace{-0.8em}
\centering
\resizebox{\textwidth}{!}{%
\setlength{\tabcolsep}{3.2pt}
\renewcommand{\arraystretch}{1.0}
\begin{tabular}{c|c|c|cccccccccccccccc|c}
\Xhline{1.1pt}
\rowcolor{gray!10}
\textbf{Method} & \textbf{Variant} & \textbf{Metric} & \rotatebox{68}{\footnotesize \textbf{CIFAR10}} & \rotatebox{68}{\footnotesize \textbf{CIFAR100}} & \rotatebox{68}{\footnotesize \textbf{STL10}} & \rotatebox{68}{\footnotesize \textbf{ImageNet}} & \rotatebox{68}{\footnotesize \textbf{Caltech101}} & \rotatebox{68}{\footnotesize \textbf{Caltech256}} & \rotatebox{68}{\footnotesize \textbf{OxfordPets}} & \rotatebox{68}{\footnotesize \textbf{Flowers102}} & \rotatebox{68}{\footnotesize \textbf{Aircraft}} & \rotatebox{68}{\footnotesize \textbf{Cars}} & \rotatebox{68}{\footnotesize \textbf{SUN397}} & \rotatebox{68}{\footnotesize \textbf{Country211}} & \rotatebox{68}{\footnotesize \textbf{Food101}} & \rotatebox{68}{\footnotesize \textbf{EuroSAT}} & \rotatebox{68}{\footnotesize \textbf{DTD}} & \rotatebox{68}{\footnotesize \textbf{PCAM}}& \textbf{AVG.} \\
\Xhline{1.1pt}
\multirow{6}{*}{TTC \color{red}+ \ourmethod} & \multirow{2}{*}{Full} & Rob. & 42.15 & 26.04 & 87.00 & 57.06 & 81.09 & 79.69 & 83.65 & 61.65 & 21.87 & 62.98 & 59.34 & 14.83 & 83.53 & 18.22 & 40.85 & 77.52 & 56.09 \\
& & Acc. & 81.25 & 56.08 & 95.79 & 52.90 & 86.52 & 82.86 & 85.83 & 62.32 & 18.33 & 55.39 & 56.25 & 13.71 & 83.02 & 50.57 & 37.39 & 53.11 & 60.71 \\
\cline{2-20}
& \multirow{2}{*}{$\lambda_1=0$} & Rob. & 16.83 & 8.99 & 71.97 & 29.91 & 60.04 & 54.43 & 34.56 & 22.10 & 8.52 & 17.32 & 31.98 & 2.85 & 36.39 & 5.66 & 17.77 & 22.32 & 27.60 \\
& & Acc. & 81.15 & 55.88 & 95.74 & 52.95 & 86.74 & 82.60 & 84.74 & 62.50 & 17.97 & 53.35 & 57.03 & 14.01 & 83.05 & 50.57 & 37.98 & 53.11 & 60.59 \\
\cline{2-20}
& \multirow{2}{*}{$\lambda_2=0$} & Rob. & 40.97 & 24.24 & 86.94 & 54.91 & 79.31 & 77.13 & 79.31 & 57.21 & 20.04 & 56.54 & 57.93 & 12.86 & 79.28 & 17.65 & 38.56 & 73.03 & 53.49 \\
& & Acc. & 81.15 & 56.08 & 95.74 & 51.08 & 86.59 & 82.26 & 84.06 & 62.21 & 17.49 & 51.46 & 55.59 & 13.36 & 82.47 & 50.57 & 37.02 & 53.11 & 60.02 \\
\hline
\multirow{6}{*}{DOC \color{red}+ \ourmethod} & \multirow{2}{*}{Full} 
& Rob. & 53.91 & 34.00 & 92.30 & 62.76 & 84.99 & 84.07 & 88.23 & 66.47 & 22.47 & 60.32 & 65.33 & 15.65 & 86.96 & 19.01 & 42.45 & 74.87 & 59.61 \\
& 
& Acc. & 80.96 & 56.28 & 95.78 & 53.24 & 86.60 & 82.89 & 85.36 & 64.34 & 17.97 & 50.58 & 57.20 & 13.71 & 83.01 & 53.06 & 37.61 & 52.98 & 60.72 \\
\cline{2-20}
& \multirow{2}{*}{$\lambda_1=0$} & Rob. & 21.69 & 11.14 & 70.30 & 36.20 & 65.24 & 59.72 & 47.97 & 28.49 & 10.29 & 22.01 & 38.10 & 3.77 & 43.64 & 6.92 & 20.64 & 31.31 & 32.34 \\
& & Acc. & 80.94 & 56.27 & 95.79 & 51.87 & 86.70 & 82.37 & 84.57 & 64.24 & 18.00 & 49.28 & 56.79 & 13.67 & 82.93 & 53.06 & 37.71 & 53.00 & 60.45 \\
\cline{2-20}
& \multirow{2}{*}{$\lambda_2=0$} & Rob. & 53.76 & 31.50 & 92.15 & 61.38 & 84.21 & 81.86 & 85.77 & 65.48 & 21.43 & 57.78 & 63.88 & 15.45 & 84.97 & 18.83 & 41.17 & 72.64 & 58.27 \\
& & Acc. & 80.96 & 56.23 & 95.78 & 51.48 & 86.52 & 82.28 & 84.08 & 63.88 & 16.62 & 49.11 & 55.66 & 13.27 & 82.69 & 53.09 & 37.07 & 53.01 & 60.11 \\
\hline
\multirow{6}{*}{MAC \color{red}+ \ourmethod} & \multirow{2}{*}{Full} & Rob. & 77.12 & 52.00 & 95.21 & 57.88 & 80.14 & 84.68 & 80.92 & 57.80 & 17.76 & 54.74 & 62.52 & 11.07 & 79.20 & 22.22 & 39.68 & 57.20 & 58.13 \\
& & Acc. & 79.96 & 48.71 & 94.96 & 55.39 & 78.85 & 82.57 & 85.31 & 60.34 & 15.51 & 49.65 & 57.55 & 10.01 & 76.57 & 26.21 & 37.55 & 60.13 & 57.45 \\
\cline{2-20}
& \multirow{2}{*}{$\lambda_1=0$} 
& Rob. & 64.96 & 40.36 & 89.80 & 43.73 & 71.30 & 73.95 & 63.89 & 43.42 & 11.70 & 36.02 & 48.30 &  6.24 & 61.11 & 19.79 & 29.73 & 23.30 & 45.48 \\
& 
& Acc. & 79.35 & 53.18 & 96.09 & 56.11 & 77.92 & 82.28 & 85.34 & 61.54 & 16.44 & 53.07 & 58.31 & 11.75 & 79.75 & 29.20 & 37.98 & 53.25 & 58.22 \\
\cline{2-20}
& \multirow{2}{*}{$\lambda_2=0$} 
& Rob. & 71.13 & 44.81 & 91.67 & 47.22 & 73.19 & 76.39 & 66.48 & 44.89 & 12.21 & 41.56 & 52.74 &  8.18 & 64.95 & 21.85 & 31.49 & 32.71 & 48.84 \\
& 
& Acc. & 82.22 & 54.97 & 96.19 & 58.09 & 78.71 & 82.94 & 84.41 & 60.68 & 16.98 & 55.58 & 59.72 & 12.77 & 80.40 & 28.98 & 37.93 & 53.17 & 58.98 \\
\Xhline{1.1pt}
\end{tabular}}
\vspace{-1.2em}
\label{tab:ablation-lambdas}
\end{table*}